\documentclass{article}

\PassOptionsToPackage{authoryear,round}{natbib}
\usepackage[preprint]{neurips_2026}
\usepackage[utf8]{inputenc}
\usepackage[T1]{fontenc}
\usepackage{amsmath}
\usepackage{amssymb}
\usepackage{booktabs}
\usepackage{graphicx}
\usepackage{float}
\usepackage[hidelinks]{hyperref}
\usepackage{microtype}
\usepackage{xcolor}
\usepackage{xspace}
\usepackage{xurl}
\usepackage{multirow}
\usepackage{longtable}
\usepackage{array}
\usepackage{titletoc}
\newcommand{\sd}{\,\textsc{sd}}

\newcommand{\slop}{\textbf{\textit{slop}}\xspace}
\newcommand{\Deslopper}{\textsc{Deslopper}\xspace}

\definecolor{SivaBlue}{HTML}{005AB5}
\definecolor{OwaisGreen}{HTML}{007A5E}
\definecolor{DeslopperPurple}{HTML}{7A3E9D}
\definecolor{ProposalOrange}{HTML}{B24C00}
\definecolor{TodoRed}{HTML}{C62828}

\makeatletter
\DeclareRobustCommand{\feedback}[1]{\@bsphack\@esphack}
\makeatother
\DeclareRobustCommand{\dontouch}[1]{#1}
\newcommand{\featuretableurl}{https://deslopper.github.io/features/}
\newcommand{\passagepairurl}{https://deslopper.github.io/passages/P007-P367/}
\makeatletter
\@for\passage@id:=P363,P364,P365,P366\do{%
  \expandafter\def\csname onlinepassage@\passage@id\endcsname{}}
\makeatother
\DeclareRobustCommand{\passageid}[1]{%
  \ifcsname onlinepassage@#1\endcsname
    \href{\passagepairurl\##1}{\textsf{#1}}%
  \else\ifcsname r@passage:#1\endcsname
    \hyperref[passage:#1]{\textsf{#1}}%
  \else
    \textsf{#1}%
  \fi\fi}
\title{Deslopper}
\author{Siva Rajesh Kasa\And Santhosh Kasa\And Owais Makroo}
\hypersetup{pdftitle={Deslopper},pdfauthor={Siva Rajesh Kasa, Santhosh Kasa, Owais Makroo}}

\makeatletter
\ExplSyntaxOn
\cs_new_eq:NN \deslop_original_sort_cites:n \NAT@sort@cites
\cs_set_protected:Npn \NAT@sort@cites #1
  {
    \tl_set:Nn \l_tmpa_tl {#1}
    \tl_replace_all:Nnn \l_tmpa_tl {rallapalli2026interpretable} {rallapalli2026biber}
    \exp_args:NV \deslop_original_sort_cites:n \l_tmpa_tl
  }
\ExplSyntaxOff
\makeatother

\begin{document}
\maketitle
\begingroup
  \renewcommand{\thefootnote}{}
  \footnotetext{This work does not relate to the authors' positions at Amazon.}
\endgroup
\begin{center}
  \small Project page: \url{https://deslopper.github.io/}
\end{center}

\begin{abstract}
\dontouch{It has been widely observed that AI-generated text, even when it carries the same meaning as a human-written one, often exhibits an uncanny divergence from it, which often manifests as incongruous shorthand, peculiar framing, formulaic sentence structures, sycophantic hedging, gratuitous details, etc. Reading such stylistically distinct text could lead to a cognitive overload for an unfamiliar cold-reader to decipher and appreciate the meaning (if any) in the AI-generated text. Practitioners use the term \textit{\textbf{slop}} to loosely describe this distinct quality of AI-generated prose. While there are several commercial tools claiming to detect AI-generated slop in texts, given their black-box and non-interpretable nature, we demonstrate that the scores vended out by these detectors can sometimes be flaky and can be unreliable. We argue that such detection attempts are fundamentally flawed as slop is not an intrinsic property of an input text that can be detected/quantified on a standalone basis; rather, slop depends on the perceived mismatch in the linguistic fingerprints between the passage and the conventions of its intended setting. E.g. same terminology such `load-bearing', `provenance', `gating', etc. that is often used in code reviews can appear out of place in a pure-mathematics paper. Thus, detecting and quantifying slop requires an explicit reference corpus corresponding to the relevant domain and task to serve as a baseline, so as to give interpretable scores as well as clear actionable insights on how to rewrite the input.}
   \dontouch{To this end, we introduce \Deslopper, an interpretable, training-free, end-to-end framework for detecting, quantifying and removing \textit{slop} from LLM outputs. By decoupling linguistic style from semantics, Deslopper builds a target linguistic profile for a given domain and task from a clean reference corpus (such as pre-LLM papers or human-written documents) by extracting over 150 stylometric features.}
   \dontouch{Next, given any candidate input text, Deslopper projects the input into this high-dimensional feature space, identifies where it diverges from the reference corpus, quantifies the divergence and constructs targeted prompts to iteratively revise those passages while ensuring no change in semantics. Through extensive testing, we show that \Deslopper can effectively identify systematic stylometric differences and rewrite the slop text as close as possible to the reference style.}

\end{abstract}

\section{Introduction}
\label{sec:intro}

\begin{figure}[t]
  \centering
  \includegraphics[width=\textwidth]{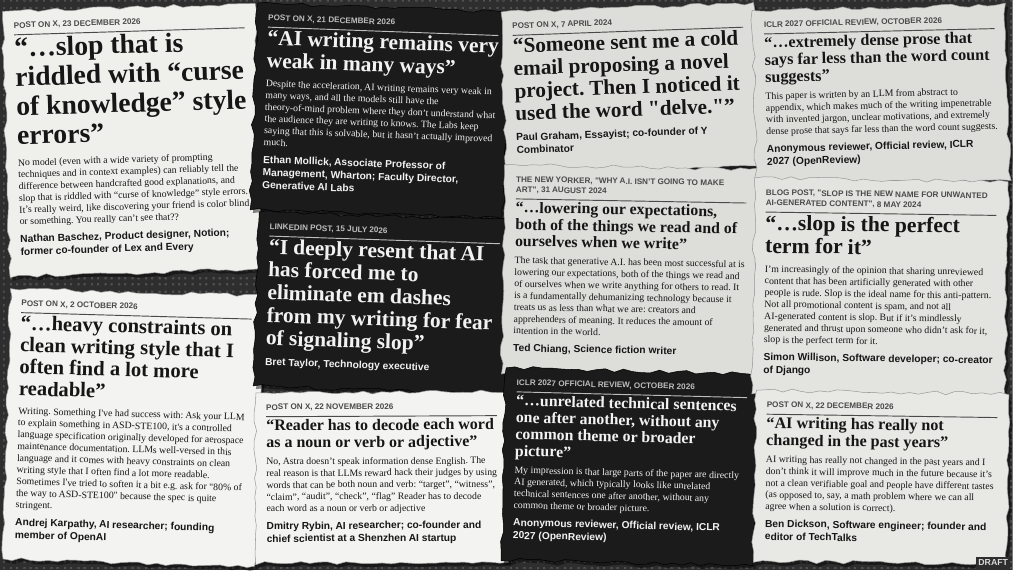}
  \caption{Examples of public commentary on stylistic patterns associated with AI-generated writing, including statements from researchers, writers, technology executives, and ICLR 2027 reviewers. 
  Sources and dates are provided in Appendix~\ref{app:quotes}.}
  \label{fig:motivation}
\end{figure}

\dontouch{Large language models (LLMs) and AI tools have lowered the entry-barrier to specialized technical domains to an extent where they have enabled non-mainstream practitioners to produce novel results, proofs, code reviews and reports at alarming rates. However, these AI-generated artifacts are frequently presented in ways that add little value to the target community, even when the underlying result is technically sound as readers often struggle to follow them when their terminology, sentence structure, and argument flow diverge from the conventions in that field \citep{clark2026hard}.}
\dontouch{In AI-generated ML papers and reviews, for example, this typically manifests as register clashes (e.g., incongruous engineering shorthand such as "load-bearing," "blast radius," or "belt-and-suspenders"), peculiar framing (e.g., dramatic pivots like "the real question is..." or "one wrinkle..."), formulaic sentence structures (e.g., repetitive "not just X—it is Y" antitheses), sycophantic hedging (e.g., deferential preambles like "worth noting" or "a compelling direction"), and gratuitous details (e.g., over-explaining textbook definitions or padding proofs with redundant summaries)\citep{chakrabarty2025salvaged,rallapalli2026biber,paech2026antislop}. Such stylistically divergent text can often hamper the flow of a first-time reader and hinder comprehension \citep{oh2026superhuman}.}


\dontouch{Practitioners typically refer to these recurring stylistic deviations in word choice, syntax, discourse flow, formatting, etc. by an overtly pejorative term known as \slop \citep{willison2024slop,paech2026antislop}. Named Merriam-Webster's 2025 Word of the Year \citep{merriamwebster2025slop}, ``slop'' has become the dominant label used to dismiss AI-generated prose \citep{miklian2026slop}, and readers have grown sensitive even to isolated words and punctuation choices (Figure~\ref{fig:motivation}). Despite rapid advances in reasoning, mathematics, and code, natively eliminating these awkward stylistic fingerprints remains an unconquered territory of LLM generation. Although commercial tools such as Pangram \citep{emi2024pangram} and GPTZero \citep{gptzero} aim to detect AI-generated text, these black-box systems offer little interpretability and can behave unreliably in practice (we illustrate specific failure modes in Appendix~\ref{app:XXX}). More importantly, their detection premise is flawed because slop is not an intrinsic property of an input text. A word or a sentence construction that is ordinary in a code review can be out of place in a pure mathematics paper as linguistic styles often strongly depend on the domain, rather than on the model that generated it \citep{rallapalli2026biber}.  Detecting slop therefore requires an explicit reference corpus, yet none of the existing commercial tools explicitly require a domain or task baseline as input. Opaque classifiers should therefore be used with care in high-stakes decisions such as conference desk rejections, journal editorial screening, triage in software repositories and academic integrity cases. Quantifying slop in an interpretable, white-box manner and addressing it constructively is the need of the hour. It is particularly important for non-native English-speaking and language-marginalized researchers, who face steep publication barriers in English-dominated venues \citep{amano2023manifold} and often rely on frontier models to draft or polish their manuscripts \citep{liang2023detectors,berdejo2023equity,kusumegi2025scientific,lepp2025gpt}. These authors need a principled way to present sound scientific work in prose that follows the conventions of their field. We define \emph{deslopping} as rewriting of slop-laden text in a manner so as to align with the conventional linguistic style of the domain/task, while preserving its exact content (such as claims, numbers, names, degree of qualifications, citations, etc.).}

\dontouch{Deslopping is feasible in principle because linguistic style and propositional content are largely separable i.e. the same semantic content can be expressed in different linguistic styles \citep{biber2009register,xu2012paraphrasing,krishna2020reformulating,jin2022survey}, and style variation can be measured largely independently of topic \citep{wegmann2022same}, a separation we also observe empirically in Appendix~\ref{sec:pca}. Existing work addresses parts of this problem. Linguistic and forensic studies have documented LLM-associated shifts in excess vocabulary, grammatical register, syntactic templates and model fingerprints \citep{kobak2025delving,reinhart2025llms,shaib2024templates,mcgovern2025fingerprints,modarres2026trace}, but they diagnose these shifts without turning the measurements into edits of a document. Antislop \citep{paech2026antislop} and PASTA \citep{anand2026pasta} suppress stylistic habits during decoding or fine-tuning, and both need token log-probabilities, internal activations or model weights. Neither can revise an already-written manuscript or work with a closed model, and Antislop targets lexical and regular-expression patterns from creative writing at a 69 to 96 percent cost in throughput \citep{paech2026antislop}. Post-hoc style transfer and trained rewriters \citep{li2018delete,paneru2026} work on completed text, but they usually need paired human and model corpora that individual authors lack, and they do not guarantee that the facts are preserved. Even slop-aware scientific rewriting can drop claims or references. \citet{oh2026science} show a revision that removed redundancy by deleting an entire sentence along with its four citations. Human post-editing moves model prose toward authentic writing \citep{chakrabarty2025salvaged,baumler2026sound}, but depends on manual expert labor. To the best of our knowledge, no training-free, interpretable, white-box, post-hoc system builds a stylistic baseline from a domain reference corpus, locates deviations in a finished document across many linguistic dimensions, guides targeted revisions and checks each revision against the source.}

\dontouch{We present a stylometric study of LLM prose against reference corpora and \textsc{Deslopper}, a training-free, white-box framework that diagnoses and revises stylistic deviations and checks each revision against the source. Our contributions are as follows.}

\begin{enumerate}
  \item \dontouch{\textbf{Limits of black-box AI detectors and the need for interpretable measurements.}}
  \dontouch{We show that scores from black-box AI detectors such as Pangram and GPTZero are unstable, exhibiting high-sensitivity to a few-word changes and cross-sentence edits; further they offer little guidance on how to rewrite a slop-laden text. Based on the observed failure modes, we document three desirable properties for a trustworthy AI-detection tool.}

  \item \dontouch{\textbf{Formulating slop as a relative divergence from a reference corpus.}}
  \dontouch{We define slop as a stylistic divergence from a reference corpus chosen for a specific domain and task (Section~\ref{sec:forensics}). Our comparisons of human and model writing show that style is partly separable from content and that most stylistic differences depend on the setting. Whole-document studies of arXiv papers from 2018 to 2026 and code reviews from 2019 to 2026 also show broad post-2022 shifts in wording, grammar and formatting that static chat word lists miss (Appendix~\ref{sec:era}).}

  \item \dontouch{\textbf{A training-free, configurable, hierarchical deslopping suite.}}
  \dontouch{We build \textsc{Deslopper} as a training-free end-to-end suite that can detect, quantify and rewrite AI-generated texts (Section~\ref{sec:suite}). It edits completed documents through coarse-to-fine revision, five ordered passes from argument structure and discourse flow down to sentence construction and word choice. At each pass the editor retrieves pre-2023 passages that make the same kind of claim and checks the revision against the source. Appendix~\ref{app:negative_models} compares two trained editors, and Appendix~\ref{app:contract} tests the automated checks on changes to scientific claims.}
\end{enumerate}

\section{Related work}
\label{sec:related}

\paragraph{What is slop and why it arises.}
\dontouch{\emph{Slop} in AI-generated text refers to the distinctive choices in word choice, syntax, discourse flow, etc. that make machine prose often awkward to read and harder to comprehend \citep{willison2024slop,chakrabarty2025polish,clark2026hard,guo2026plain,oh2026superhuman}. These patterns can occur at various stages of the modern language-model pipeline such as pretraining, post-training, and inference. During pretraining, models memorize frequently occurring part-of-speech templates in the training corpus \citep{shaib2024templates}; further, the use of synthetic model-generated training data erodes the rarer forms of natural language text, thereby further exacerbating this phenomenon \citep{shumailov2024collapse}. Post-training preference alignment techniques can also contribute to slop wherein stylistic conventions are inherited from small annotator pools \citep{ouyang2022instructgpt,chooi2026stylistic}, where generation collapses to standard phrases and styles \citep{juzek2025overuse,zhang2025verbalized,zhang2025lists} at the expense of stylistic diversity \citep{kirk2023rlhf}. Reinforcement learning with verifiable rewards and length penalties push reasoning traces and final answers toward compressed, non-standard English filled with dense nominalizations, inanimate subjects, and reduced object relative clauses that strain human incremental processing \citep{schoen2025antischeming,clark2026hard}. Inference-time choices such as sampling, summarization, watermarking, etc. can also contribute to slop. \citet{holtzman2020degeneration} showed that decoding strategies that maximize likelihood, such as beam search, produce repetitive and low-diversity text. Sampling methods such as nucleus sampling were subsequently explored as a way of mitigating this problem. Long multi-turn or agentic trajectories suffer from answer bloat, premature commitment, and persistent persona drift \citep{laban2025lost,ding2026contextecho,oh2026superhuman}. Token-level watermarking can also bias lexical choice by tilting sampling toward green-listed tokens \citep{kirchenbauer2023watermark,giboulot2024watermax}, although large-scale deployment tests of tournament watermarking found minimal quality loss \citep{dathathri2024synthid}. Because these factors operate simultaneously from pretraining through deployment, slop cannot be eliminated by a fixed list of banned words or phrases nor through simple prompting strategies \citep{oh2026science, paech2026antislop}.}

\paragraph{Detecting slop and the limits of lexical and discriminative methods.}
\dontouch{Public commentary and commercial guides often equate machine writing with overused words and surface formatting patterns \citep{pangram2025phrases,pangram2026signs,liang2024monitoring,kobak2025delving}, yet static lexical counts capture only a transient layer of LLM style that fades as models and prompts change. More sophisticated approaches such as classical stylometric and model-attribution studies use Biber's grammatical register features or part-of-speech n-grams to fingerprint generators \citep{biber1995dimensions,biber2009register,reinhart2025llms,mcgovern2025fingerprints,modarres2026trace}, while separate lines of authorship work show that topic must be separated from writing style \citep{stamatatos2017authorship,sari2018topic}. Automated AI-text detectors can classified into two groups: zero-shot methods score probability curvature or cross-model perplexity ratios \citep{mitchell2023detectgpt,bao2024fastdetectgpt,hans2024binoculars}, and supervised discriminative classifiers train neural backbones on human and synthetic pairs, both in open benchmarks \citep{hu2023radar,dugan2024raid} and in commercial systems such as Pangram and GPTZero \citep{emi2024pangram,gptzero}. Both families share three structural limits when applied to scientific prose. First, they score text in isolation with no input for a target domain, task, or historical era.}
\dontouch{Second, discriminative classifiers readily latch onto surface shortcuts in their training mix \citep{geirhos2020shortcut,park2024shortcuts,jung2026shortcut} and lose reliability under light paraphrasing \citep{krishna2023paraphrasing}. Third, coupled segment decoders and context-sensitive neural heads produce score saturation, minimal-edit instability, and cross-sentence spillover in our perturbation audits. AI-detectors have also come under the scanner for their bias in real-world deployment as they can carry consequences for the authors whose texts are flagged. Early detectors flagged most human TOEFL essays as AI-generated \citep{liang2023detectors}, but that comparison drew native and non-native essays from different assignments and age groups. Later evaluations report far fewer false positives for some tools on pre-2019 human theses and abstracts \citep{erol2025academic,vanvlasselaer2026whowrote}, yet error on human text grows as human writing changes over time \citep{ren2026moving}. The same suspicion also appears in peer review, where researchers report reviewers treating a perceived ``GPT style'' as a sign of an author's background \citep{lepp2025gpt}. In education, accusations based on these scores bypass due process and penalize multilingual students, some of whom turn to LLMs only to look less machine-like \citep{giray2026detectors}. When Pangram was run on 1,163 current theses without ground truth, it flagged 45.5\%, a rate that institutions can easily mistake for confirmed AI use \citep{vanvlasselaer2026whowrote}. Our \textsc{Deslopper} suite departs from both static word lists and opaque discriminative classifiers. Instead of a single AI-versus-human score, it reports a Slop Index that controls for topic and is measured against a reference corpus for a chosen domain and era. Beyond lexical cues, it measures clause syntax, rhythm, Penn Discourse Treebank relations and connectives \citep{prasad2008pdtb,webber2019pdtb3}, thematic progression \citep{danes1974functional}, and Rhetorical Structure Theory trees \citep{mann1988rst}.}

\paragraph{Existing deslopping and text-revision tools.}
\dontouch{Recent deslopping approaches attempt to suppress unwanted stylistic habits during generation, but their access requirements and narrow linguistic scope limit their use on post-hoc rewriting of generated text. Antislop \citep{paech2026antislop} steers the decoding away from overused n-grams through backtracking sampling or fine-tuning, and PASTA \citep{anand2026pasta} subtracts an aligned-minus-base direction from the internal model activations at inference time. Both methods require access to token log-probabilities, hidden states, or model weights, so neither can revise an already completed manuscript or run on closed APIs. Antislop also targets lexical lists and a single sentence pattern drawn from creative-writing prompts at a steep throughput penalty. Post-hoc text style transfer and trained humanizers work on finished drafts \citep{li2018delete,mir2019evaluating,krishna2020reformulating,paneru2026}, yet they rely on parallel corpora or fine-tuned small rewriters that frequently break technical fidelity in specialized prose. General-purpose LLM editing benchmarks and studies of machine-edited text confirm that unguided prompts drop citations, alter numbers, or shift claim strength \citep{artemova2025beemo,jourdan2025identifying,oh2026science}. Human post-editing workflows such as LAMP \citep{chakrabarty2025salvaged} and preference-guided personalizers \citep{baumler2026sound} improve naturalness, but they depend on manual expert effort and do not scale to routine manuscript revision. \textsc{Deslopper} fills this gap with a training-free, post-hoc suite that requires no generator weights, log-probabilities, or paired training data. Its coarse-to-fine revision loop translates corpus-relative linguistic diagnostics into five ordered passes from argument structure down to word choice, retrieves role-matched pre-2023 examples from the target field, and enforces automated content-preservation checks on numbers, units, citations, equations, and negations after every pass.}

\section{Desired properties for Detection, Quantification and Deslopping}
\label{sec:detectors}

\begin{figure}[!htbp]
\centering
\includegraphics[width=\linewidth,height=0.84\textheight,keepaspectratio,alt={Before. \dontouch{If an output omits a block, there is no generated block to score against the reference block, so comparisons that \textcolor{teal!65!black}{\textbf{use}} only aligned blocks provide no direct feedback about the missing block.} After. \dontouch{If an output omits a block, there is no generated block to score against the reference block, so comparisons that \textcolor{teal!65!black}{\textbf{employ}} only aligned blocks provide no direct feedback about the missing block.}}]{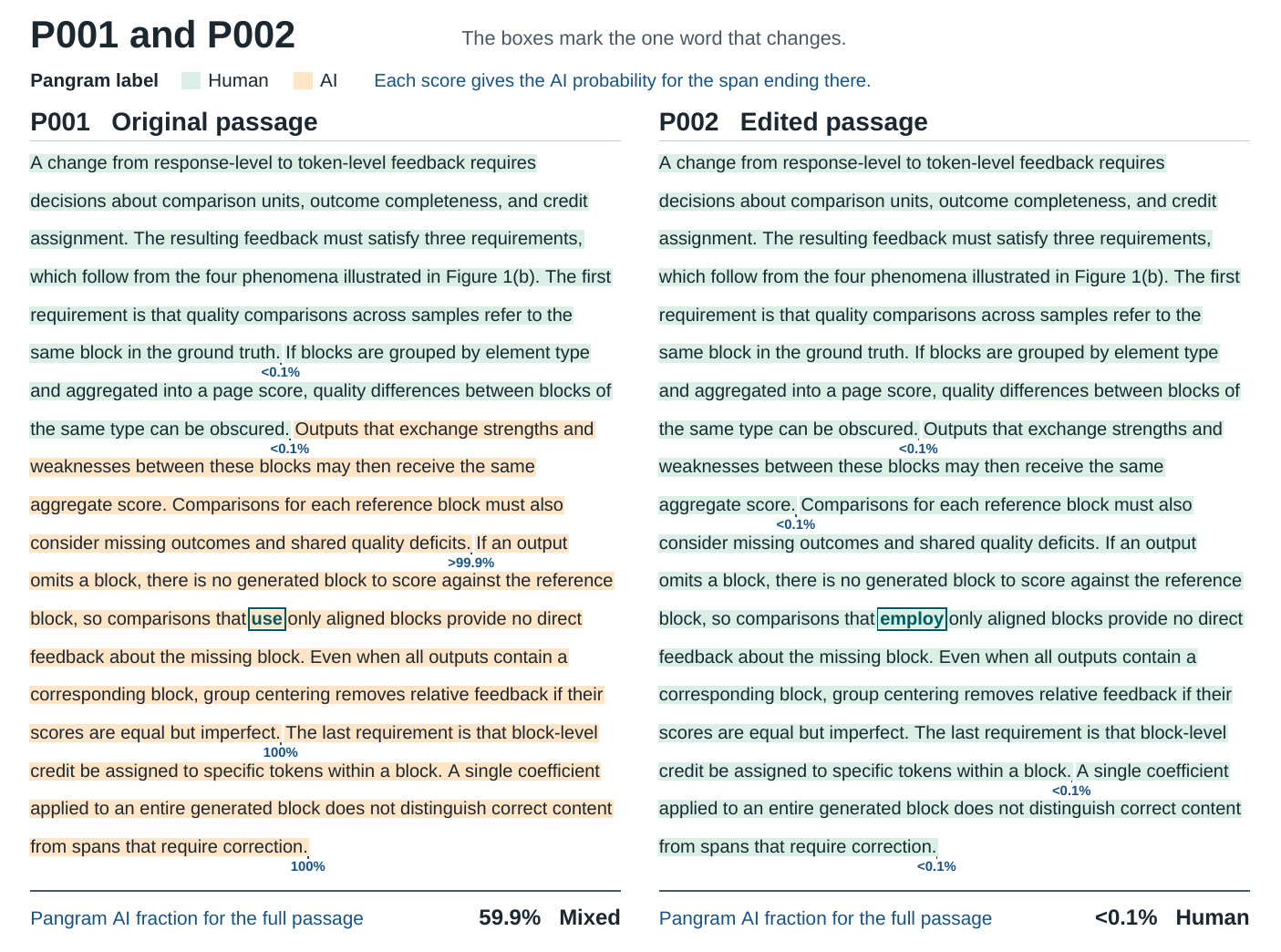}
\caption{Replacing \emph{use} in \textsf{P001} with \emph{employ} in \textsf{P002} changes the Pangram label from Mixed to Human.}\label{fig:P001-P002}\label{passage:P001}\label{passage:P002}
\end{figure}

\dontouch{In this section, we argue that there should be a unified modelling framework for detecting and quantifying slop, as well as the same framework should also be guiding the rewriting process i.e. the deslopping. First, we highlight some of the problems associated with using the current state of the art black box detectors for the deslopping process and towards the end of this section, we list the desired properties of an ideal modeling framework and tabulate how existing detectors/approaches as well as our proposed \Deslopper framework fare on these properties.  

\dontouch{An author whose text passage gets flagged with a high AI-detection score needs to know which textual features are contributing to the score and by how much, which aspects of their linguistic style differs from the convention in that particular domain/task, and what sort of text edits would bring the passage closer to those conventions. Existing black-box AI detectors such as Pangram \citep{emi2024pangram} or GPTZero \citep{gptzero} treat every text input as if it belongs to one common domain/task and output highlighted parts of the passage along with their corresponding AI detection scores. Even if one were to keep aside the lack of a reference-corpus in grounding the scores for a moment and treat these detectors' scores as the true north star for deslopping, even then the current versions of  black box detectors are completely unreliable for guiding the deslopping process for the following three reasons: \emph{minimal-edit instability}, \emph{cross-sentence spillover} and \emph{saturation}.}

\dontouch{Throughout the paper, each passage carries an identifier such as \passageid{P001}. Original passages are taken from ICLR 2027 submissions, and every edited version receives its own identifier, so a pair such as \passageid{P001} and \passageid{P002} denotes a passage before and after an edit. Each identifier refers to one fixed text; the full list is available at \url{https://deslopper.github.io/passages/}.}

\dontouch{\emph{Minimal-edit instability} refers to the situation where a small change in the text input leads to a large change in the output score. In Figure~\ref{fig:P001-P002}, \passageid{P001} and \passageid{P002} differ by one word, where \emph{use} becomes \emph{employ}. Both versions say that scoring only aligned blocks gives no feedback about a missing block. Yet Pangram changes its label from Mixed to Human and its AI fraction from 59.9\% to less than 0.1\%. An author naively trusting the black-box Pangram score would have reason to prefer \emph{employ}, even though the substitution leaves the claim intact.}

\dontouch{\emph{Cross-sentence spillover} refers to the scenario where an edit to one sentence can change the score for another text which would confuse an author trying to rewrite on the basis of these detector scores. In Figure~\ref{fig:P005-P006}, we changed ``different trade-offs'' in \passageid{P005} to ``distinct trade-offs'' in \passageid{P006}. Farther down, the sentence beginning ``StepSearch (Zheng et al., 2025) is trained'' has exactly the same wording in both \passageid{P005} and \passageid{P006}, and yet Pangram lowers its AI probability for that untouched sentence from 95.0\% to 0.4\% and changes its label from AI to Human (Figure~\ref{fig:P005-P006}). This demonstrates how unreliable the individual scores of these black box detectors are.}

\emph{Saturation} refers to the scenario where the input texts have high-slop and various rewritten versions receive the same extreme score (by convention, 1 means AI), so the author cannot tell which version has brought the writing closer to the reference corpus. For example, \passageid{P007} has been flagged entirely for AI slop by Pangram. In Figure~\ref{fig:P007-P367} we show the same passage after editing (\passageid{P367}). Its Slop Index falls from 0.486 to 0.118, yet Pangram gives both complete texts a 100\% AI fraction. Essentially, Pangram scores max out at these levels of slop and cannot guide in the rewriting process.}

\dontouch{We also observed minimal-edit instability, cross-sentence spillover and saturation with GPTZero (Appendix~\ref{app:fullpassages}, Figures~\ref{fig:P003-P004} and~\ref{fig:P040-P369}).}




\dontouch{Beyond score stability and interpretability, an author revising a candidate passage needs to know which constructions depart from the conventions of the field. Phrase lists, such as the one Pangram publishes \citep{pangram2025phrases} and Antislop's counts of expressions more frequent in model writing than in its human corpus \citep{paech2026antislop}, catch repeated wording only. If every sentence in a paragraph opens with the same construction in different words, no entry in a phrase list recurs. Table~\ref{tab:editing_properties} therefore also asks whether a tool covers sentence construction, rhythm and relations across sentences, who chooses the reference corpus, whether the period of writing matters, and how much a feature depends on the topic.}

\dontouch{The table also records what each tool needs in order to run on a completed passage. DetectGPT compares the passage with perturbed versions using their log probabilities \citep{mitchell2023detectgpt}. Antislop's lexical counter runs on a draft, but its sampler needs token probabilities to suppress a string during writing \citep{paech2026antislop}. PASTA changes model activations during generation and relies on separate AI detectors to evaluate the text \citep{anand2026pasta}.}

\dontouch{On minimal edits, both Antislop and \Deslopper were stable (Appendix~\ref{app:open_detector_fragility}).}

\begin{table}[!htbp]
\centering
\caption{Capabilities of the six tools on a completed passage. In the linguistic coverage rows a check means that the tool identifies the construction. The scores are those of the Pangram and GPTZero APIs, DetectGPT, Antislop's lexical counter and the \Deslopper Slop Index.}
\label{tab:editing_properties}
\begingroup
\newcommand{\yes}{\ensuremath{\checkmark}}
\newcommand{\partly}{{\fontencoding{U}\fontfamily{wasy}\selectfont\rlap{\char71}\char35}}
\newcommand{\no}{\ensuremath{\times}}
\newcommand{\na}{\textemdash}
\footnotesize
\setlength{\tabcolsep}{2pt}
\renewcommand{\arraystretch}{1.08}
\begin{tabular*}{\linewidth}{@{\extracolsep{\fill}}l*{6}{c}@{}}
\toprule
Property & Pangram & GPTZero & DetectGPT & Antislop & PASTA & \Deslopper \\
\midrule
\multicolumn{7}{@{}l}{\textbf{Score stability and interpretability}}\\
Minimal-edit stability in our experiments & \no & \no & \partly & \yes & \na & \yes \\
No spillover in scores or lexical matches\textsuperscript{1} & \no & \no & \na & \yes & \na & \yes \\
Graded score without a probability ceiling & \no & \no & \yes & \yes & \na & \yes \\
Identifies the construction behind a finding & \no & \no & \no & \yes & \na & \yes \\
\addlinespace[3pt]
\multicolumn{7}{@{}l}{\textbf{Explicit linguistic coverage}}\\
Words and phrases & \no & \no & \no & \yes & \no & \yes \\
Parsed syntax and clause structure & \no & \no & \no & \no & \no & \yes \\
Discourse, rhythm and formatting & \no & \no & \no & \partly & \no & \yes \\
\addlinespace[3pt]
\multicolumn{7}{@{}l}{\textbf{Reference-corpus grounding}}\\
Domain and task reference without retraining & \no & \no & \no & \partly & \no & \yes \\
Reference by era & \no & \no & \no & \no & \no & \yes \\
Screens style features for topic dependence & \no & \no & \no & \no & \no & \yes \\
\addlinespace[3pt]
\multicolumn{7}{@{}l}{\textbf{Unified workflow and deployment}}\\
Detects and quantifies patterns or AI writing & \yes & \yes & \yes & \partly & \na & \yes \\
Revises a completed passage & \na & \na & \na & \no & \no & \yes \\
Works without generator weights or log probabilities & \yes & \yes & \no & \partly & \no & \yes \\
Uses the same findings to score and revise & \na & \na & \na & \partly & \no & \partly\textsuperscript{3} \\
Checks source content after revision\textsuperscript{2} & \na & \na & \na & \no & \no & \yes \\
\bottomrule
\end{tabular*}
\par\smallskip
\begin{minipage}{\linewidth}\footnotesize\raggedright
\yes\ directly supported\quad \partly\ limited support\quad \no\ unsupported or observed failure\quad \na\ outside the tool's role\par\smallskip
\textsuperscript{1}For Pangram and GPTZero this row compares AI scores on identical text. For the lexical checks consider an Antislop pattern such as “It wasn't just X. It was Y.” Both sentences belong to the match. A change to either can remove it. Some \Deslopper warnings depend on the parser. In \passageid{P061} we removed a comma from \passageid{P040}. A clause warning changed elsewhere in the passage and the Slop Index went from 0.422 to 0.399.\par
\textsuperscript{2}Numbers, units, names, explicit negations, citations and protected spans can be compared directly with the source. A revision may still shift a claim’s scope or strength, as in the authors’ disclosure in Section~\ref{sec:layer_findings}.
\par \textsuperscript{3}The editor can highlight a word or a grammatical construction. For the index we also use properties of a paragraph that depend on more than one sentence.
\end{minipage}
\endgroup
\end{table}

\dontouch{Section~\ref{sec:forensics} explains how we use papers from the author's field to choose constructions the editor can flag. A difference between two sets of papers can just be a difference in what they are about. Table~\ref{tab:topic_proxies} gives examples of features we put aside on those grounds.}

\section{\Deslopper: Detection and Quantification}
\label{sec:forensics}
\label{sec:data}

\begin{figure}[H]
  \centering
  \makebox[\linewidth][c]{\includegraphics[width=1.16\linewidth,alt={Deslopper compares a draft with a domain reference corpus, computes six category scores, revises the passage in five passes, and checks the revision against the source.}]{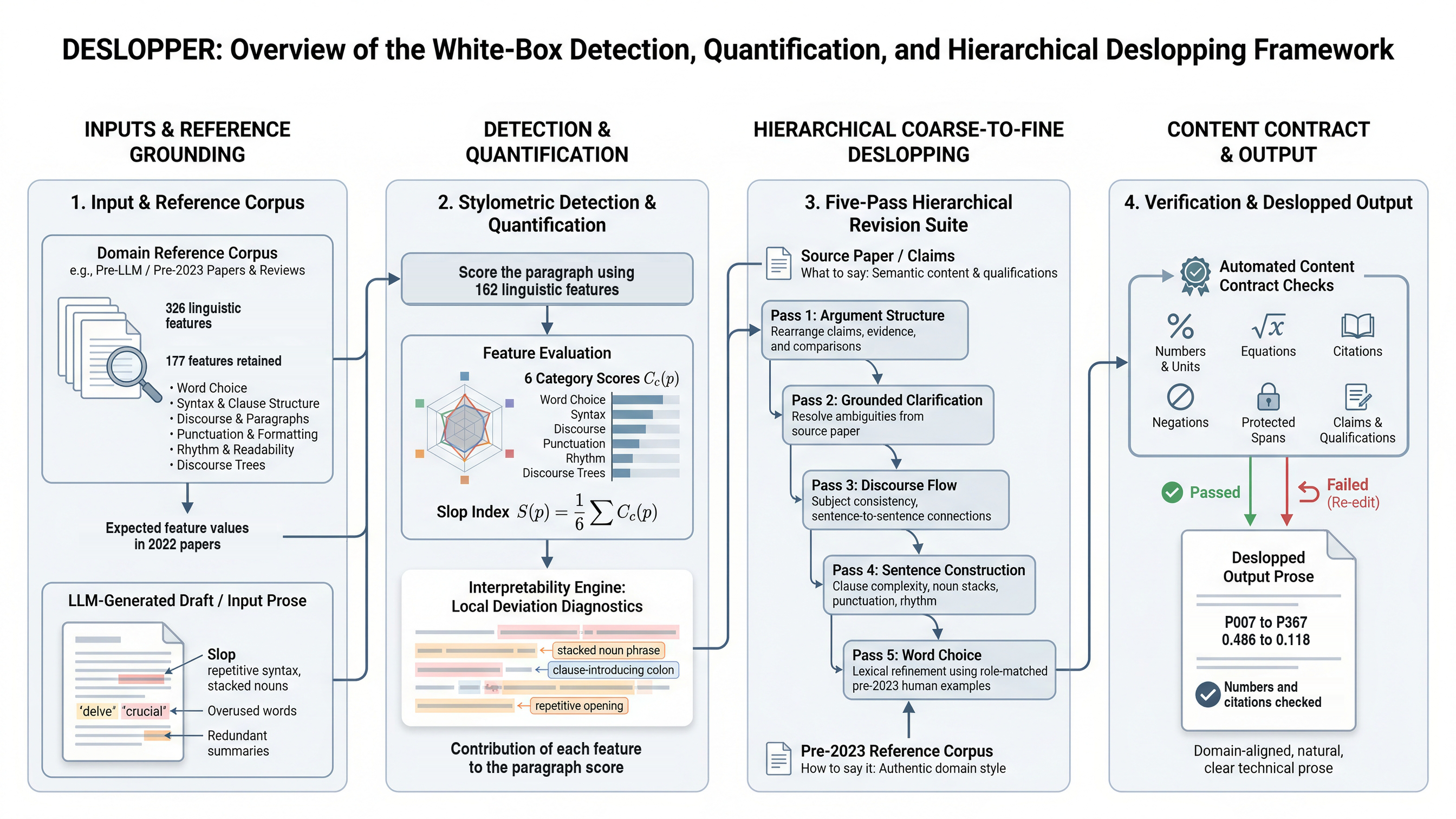}}
  \caption{An illustration of the \Deslopper framework.}\label{fig:deslopper_overview}
\end{figure}

\dontouch{In Section~\ref{sec:detectors} we discuss how a high AI-detection score by a black-box detector can be unreliable and offers the author little guidance on how to rewrite the passage. In this section, we turn to the questions of how can we can ground the AI detection on a reference corpus, vend out an interpretible score and show the author which parts of the writing account for its score?  We use a reference corpus for the intended domain to identify unusual linguistic constructions. For each finding, the proposed \Deslopper identifies the part of the input that prompted it and points out how it contributes to the \emph{Slop Index} score (will be defined next). Through out the rest of the paper, we illustrate our framework on the domain of Machine Learning literature but the same framework can be run on any domain.} Figure~\ref{fig:deslopper_overview} follows a passage from scoring through revision.

\subsection{Which aspects of writing do we compare?}
\label{sec:collections_features}
\label{sec:recurring_diffs}



\feedback{who the heck will understand `areas of writing'? What does existing relevant literature use? Also why do you use 43 and eight (like numbers and text)?? can't you maintain consistency? or is the norm? you should explain in non ai slop jargon on how got the 158 features from the 307 dimensions in max 1-2 lines.}

\dontouch{\citeauthor{przystalski2026stylometry} (\citeyear{przystalski2026stylometry}) did a like-for-like comparison on topics using categories of vocabulary, grammar and punctation based features.} \dontouch{\citeauthor{reinhart2025llms} (\citeyear{reinhart2025llms}) used 66 individual features spanning vocabulary, grammar and rhetoric to compare human-authored and LLM-generated writing and the ways writers address their readers. We casted a wider net and considered 326 linguistic features across 12 categories of features, including cohesion across sentences, argument structure and rhythm. We sourced these 326 features from 12 categories (Table~\ref{tab:section4_feature_categories}). To see which of these features consistently differed between human-authored and LLM-generated writing, we compared 17,571 LLM-generated texts from 43 datasets with 6,593 human-authored texts from 8 datasets. We refer to these texts as Collection~1 (Table~\ref{tab:section4_sources}).}

\dontouch{We examined the 326 linguistic features by hand and kept 220 that described how authors phrased their claims, including how they began sentences, how much sentence length varied, and how they used punctuation.} For each of these features \(j\), let \(c_j\) denote the fraction of texts in Collection~1 with an observed value and \(u_j\) the number of distinct observed values. The set \(\mathcal A=\{j:c_j\geq 0.80,\ u_j\geq 6\}\) contained 193 features.

\dontouch{The human-authored and LLM-generated texts in Collection~1 were not collected as one-to-one rewrites, so differences in text length or topic could confound any feature-level comparisons. For each of the 193 linguistic features in a given text, we used the human-authored texts in Collection~1 to estimate the expected value conditioned on its length.} Let \(y_{ij}\) denote the standardized difference between the observed and expected values of feature \(j\) in text \(i\) (Appendix~\ref{app:score_weights}). \dontouch{We then tested how well we could predict each feature's length-adjusted value from the words a text contained and how often they appeared. We gave more weight to words that appeared in fewer texts (TF-IDF word usage).}

{
\dontouch{We used ridge regression to predict each length-adjusted linguistic feature from the first 100 components of the TF-IDF matrix, with five-fold cross-validation on Collection~1 grouped by dataset and prompt. Let \(\widehat y_{ij}\) denote the prediction for text \(i\) when held out and \(\bar y_j\) the mean of \(y_{ij}\) over Collection~1. \textcolor{black}{\dontouch{We dropped the 16 features for which word usage accounted for at least half the variation, leaving 177, including all 19 discourse-tree features.}} In terms of the held-out coefficient of determination \(R_j^2\), the retained features form the set \(\mathcal F\),}
\begin{equation}
  R_j^2 = 1 - \frac{\sum_i (y_{ij}-\widehat y_{ij})^2}
                      {\sum_i (y_{ij}-\bar y_j)^2},
  \qquad
  \mathcal F = \{j\in\mathcal A : R_j^2 < 0.50\}, \qquad |\mathcal F|=177.
  \label{eq:linguistic-feature-selection}
\end{equation}
\par}

\dontouch{For example, we excluded average word length (\(R^2=0.68\)) and retained variety in sentence openings (\(R^2=0.32\)). Sentences can begin with a subject, a preposition or an adverb, for example. For 4 of the 43 datasets of LLM-generated texts, we compared each feature mean with its mean in the corresponding human-authored dataset. For example, in the SciHRA dataset of research abstracts~\citep{naguleswaran2025scihra}, we compared the mean variety of sentence openings in GPT-4o abstracts with that in human-authored abstracts of the same papers. For the other 39, we used the average of the feature means from the 8 human-authored datasets, giving each dataset equal weight. In 41 of the 43 comparisons, LLM-generated texts had less varied sentence openings, on average, than human-authored texts.}

\dontouch{The \href{\featuretableurl}{online table} gives the feature definitions, and Figure~\ref{fig:scihra_pca} compares style and subject matter in research abstracts using a separate set of 1,014 features from SciHRA. To decide which phrases to flag and how much weight to give them, the author needs examples of how people write in that field and for that task.} In Section~\ref{sec:paragraph_score}, we use a reference corpus of research papers to determine how much each feature contributes to the Slop Index for a paragraph.

\feedback{does this paragraph connect the above paragraph with the below one? Reply to this to me in the Kiroom without edit?}

\setlength{\tabcolsep}{4pt}
\renewcommand{\arraystretch}{1.10}
\begin{longtable}{@{}>{\raggedright\arraybackslash}p{0.23\linewidth}>{\raggedright\arraybackslash}p{\dimexpr0.77\linewidth-2\tabcolsep\relax}@{}}
\caption{The 12 categories of linguistic features considered in Collection~1.}\label{tab:section4_feature_categories}\\
\toprule
\textbf{Feature category} & \textbf{Corresponding features} \\
\midrule
\endfirsthead
\toprule
\textbf{Feature category} & \textbf{Corresponding features (continued)} \\
\midrule
\endhead
\bottomrule
\endfoot
Word choice and word forms & Vocabulary size relative to text length, word length, function words, contractions, nouns formed from verbs, words ending in \emph{-ing}, and recurring word pairs such as \emph{matched controls}. We compare word use with TF-IDF and the era lexicon. \\
Sentence structure & Depth of the parse tree, distance between grammatically dependent words, subject and object length, modifiers per noun, verb tense, and sequences of parts of speech. \\
Clause structure & Clauses per sentence, simple and compound sentences, coordination (\emph{and}), subordination (\emph{because}), depth of nested clauses, and trailing clauses such as \emph{enabling faster inference}. \\
Information structure & Sentence openings, topic changes, the order of familiar and new information, active and passive voice, and whether the writer says who performed the action. \\
Cohesion across sentences & Distance between mentions of the same entity and use of a pronoun or repeated noun. For adjacent sentences we record shared words, similarity in meaning and explicit connectives. \\
Discourse relations & Evidence, cause, elaboration and contrast between statements. We record whether the writer makes the relation explicit. The 19 discourse-tree features describe the number of discourse units per 100 words, the depth of the tree relative to its size, and the shares of relations such as elaboration and contrast \citep{mann1988rst}. \\
Argument structure & Claims per piece of evidence, support for each claim, type of evidence, qualifications, rebuttals, and whether the evidence precedes the conclusion. \\
Rhetorical devices & Repeated sentence openings, three-part lists, paired contrasts, questions followed by answers, metaphors, and short emphatic sentences at the end of a paragraph. \\
Register and genre & Narrative and informational language, abstract and concrete terms, overt persuasion, and conventional order. An introduction, for example, may identify a gap in the literature before stating the contribution. \\
Rhythm & Mean and variation in sentence length, runs of similar lengths, alternating long and short sentences, punctuation spacing, variation in paragraph length, and recurring rhythms in longer documents. \\
Stance and reader interaction & Hedges (\emph{may}), expressions of certainty (\emph{clearly}), direct address, self-reference, questions, recommendations, signposting and restatement \citep{hyland2005stance}. \\
Author and source signatures & Sequences of characters and parts of speech, punctuation, spelling, abbreviations and formatting. Several texts by the same author show which habits recur across topics and genres. \\
\end{longtable}

\feedback{we need to give the full table of where the texts came from -- but instead of kiroom conversations, say personal assistant conversations; also instead of passages splitting research library and indivdiual authors collection into two rows, make it one row and just say research papers; also add number of groups as additional column in the same paper}

\begin{table}[H]
\centering
\small
\setlength{\tabcolsep}{4pt}
\caption{Sources of LLM-generated and human-authored texts in Collection~1.}\label{tab:section4_sources}
\begin{tabular}{@{}>{\raggedright\arraybackslash}p{0.52\linewidth}rrrr@{}}
\toprule
& \multicolumn{2}{c}{LLM-generated} & \multicolumn{2}{c}{Human-authored} \\
\cmidrule(lr){2-3}\cmidrule(l){4-5}
\textbf{Source} & \textbf{Datasets} & \textbf{Texts} & \textbf{Datasets} & \textbf{Texts} \\
\midrule
Public Hugging Face datasets of model answers & 37 & 10,317 & 0 & 0 \\
Arena conversation answers & 1 & 800 & 0 & 0 \\
Beemo answers & 1 & 2,187 & 1 & 2,187 \\
SciHRA research abstracts & 1 & 330 & 1 & 330 \\
Technical tasks on academic passages (9 Claude versions) & 1 & 2,422 & 1 & 442 \\
Claude answers on fixed subjects and their source passages & 1 & 180 & 1 & 10 \\
Personal assistant conversations & 1 & 1,335 & 1 & 300 \\
Research papers & 0 & 0 & 3 & 3,324 \\
\midrule
\textbf{Total} & \textbf{43} & \textbf{17,571} & \textbf{8} & \textbf{6,593} \\
\bottomrule
\end{tabular}
\end{table}

\feedback{just put an asterisk and a footnote after v1 in `Slop Index v1`, depending on which datasets and features one considers to include the Slop Index definition will change; we use v1 to tie it to this particular datasets and features}

\subsection{How we score a paragraph}
\label{sec:paragraph_score}




{
\dontouch{For each feature selected in Section~\ref{sec:collections_features}, we compare the value in a paragraph with the value expected for a paragraph of that length in a 2022 research paper. For the direction of the score, we compare the change from 2018 to 2022 with the change from 2022 to 2026.}

\dontouch{
\dontouch{Collection~2 contains arXiv papers in the fields of computational linguistics, computer vision and machine learning from 2018, 2022 and 2026. For each field and year, we used 46 papers to define the index and 46 to test it.}
We could use only 162 of the 177 features from Collection~1 to score paragraphs as nine of the features had a value for fewer than 80\% of paragraphs in at least one field and year and 5 of the features showed too little variation among the 2022 reference paragraphs in at least one field. We also set aside the count of openings the sentence parser failed to classify.}

\dontouch{For a paragraph \(p\) of \(n_p\) words, let \(x_j(p)\) be its value for feature \(j\). In each field \(f\), we fit \(\widehat\mu_{jf}(n)=a_{jf}+b_{jf}\log n\) to the 2022 reference paragraphs. With \(\widehat\sigma_{jf}\) the standard deviation of the residuals, we standardize the feature and limit it to \([-3,3]\) using}
\begin{equation}
  z_{jf}(p) =
    \operatorname{clip}_{[-3,3]}\!\left(
       \frac{x_j(p)-\widehat\mu_{jf}(n_p)}{\widehat\sigma_{jf}}\right).
  \label{eq:paragraph-feature}
\end{equation}
\dontouch{A missing feature value contributes zero.}

\dontouch{In year \(t\), let \(\bar z_{j,t}\) be the average of the three field means on the papers used to define the index. The direction \(d_j\) is the sign of the difference between the two four-year changes,}
\begin{equation}
  d_j = \operatorname{sgn}\!\left[
      (\bar z_{j,2026}-\bar z_{j,2022})
      -(\bar z_{j,2022}-\bar z_{j,2018})\right].
  \label{eq:paragraph-feature-direction}
\end{equation}
\dontouch{We use the signed value \(v_j(p)=d_j z_{jf}(p)\) for an arXiv paragraph in field \(f\) and \(v_j(p)=\tfrac{d_j}{3}\sum_f z_{jf}(p)\) for an ICLR passage, averaging over the three fields.}

\dontouch{Let \(\mathcal G_c\) denote the groups of features in category \(c\). Features in the same group have pairwise absolute correlations of at least 0.90 on the papers used to define the index (Appendix~\ref{app:score_weights}). The three measures of relative clauses, for example, count as one group in the syntax score.}

\dontouch{Averaging over groups gives the category score \(C_c(p)\), and averaging over categories gives the \emph{Slop Index}{\renewcommand{\thefootnote}{\fnsymbol{footnote}}\footnote[1]{The scale of the index depends on the reference corpus and features that authors choose for their domain and task.}} \(S(p)\).}
\begin{equation}
  C_c(p) = \frac{1}{|\mathcal G_c|} \sum_{G\in\mathcal G_c}
                 \frac{1}{|G|} \sum_{j\in G} v_j(p),
  \qquad
  S(p) = \frac{1}{6}\sum_{c=1}^{6} C_c(p).
  \label{eq:slop-index}
\end{equation}
\dontouch{When \(S(p)>0\), the paragraph differs from the 2022 reference on average in the directions \(d_j\).}

Averaging the six category scores in Table~\ref{tab:paragraph_score} gives a Slop Index of 0.486 for \passageid{P007} and 0.118 for the revised passage, \passageid{P367} (Figure~\ref{fig:P007-P367}). Word choice has the highest score in the original paragraph (1.280).\par}

\begin{table}[H]
\centering\small
\caption{Slop Index for \passageid{P007} and \passageid{P367}. The last row is the mean of the six rows above it, calculated before rounding.}
\label{tab:paragraph_score}
\begin{tabular}{@{}lrr@{}}
\toprule
Linguistic features & Original (\passageid{P007}) & Revised (\passageid{P367}) \\
\midrule
Word choice & 1.280 & 0.960 \\
Syntax and clause structure & 0.410 & 0.088 \\
Discourse and paragraphs & 0.271 & \(-0.184\) \\
Punctuation and formatting & 0.466 & 0.040 \\
Rhythm and readability & 0.443 & \(-0.307\) \\
Discourse trees & 0.045 & 0.111 \\
\midrule
Slop Index & 0.486 & 0.118 \\
\bottomrule
\end{tabular}
\end{table}

\dontouch{The largest change between the original and revised passages in Table~\ref{tab:paragraph_score} is the decrease in the rhythm and readability score. Section~\ref{sec:suite} describes the five passes Gemini Neon High used to revise \passageid{P007} into \passageid{P367}.}

\feedback{instead of describing what this text is like an idiot, just give the text here and refer it and remove this stupid description of P007}
\feedback{what the heck is this why statement; moron, does anybody write like this??}
\feedback{does a cold reader understand what the heck are these pre 2023 papers or iclr sumbissions like where they land from???? }
\feedback{what the heck is this why statement; moron, does anybody write like this??}
\feedback{are these taken from ICLR 2027 submissions? Why not just say Openreview and Arxiv from 2027; this 4 is unnecessarily adding a distraction; I am not sure man why you are such a moron. I also think Slop Index v2 fixed this already. Haven't you told you this already in the Kiroom you moron??? Why are you confusing the reader funther??? Also state that we are using these as representatives of pre-slop era and post-slop era}
\feedback{approved, add it appropriately. I removed the dont touch}
\feedback{Also I think Slop Index v2 is ready; read that particular thread thoroughly and make changes here thoroughly. Check using Neon for any AI slop for any parts of this section. I want this whole section to be without any slop. Use pangram to check the scores. What ever Slop Index v2 fixed update it accordingly surgically}

\section{\Deslopper: Rewriting}
\label{sec:suite}
\label{sec:eval}
\label{sec:iclr}

\dontouch{Section~\ref{sec:forensics} identifies where a passage departs from its reference corpus. This section describes how \Deslopper uses those findings to revise the passage while preserving its scientific content. The editor reads the full paper, because a passage often relies on distinctions made elsewhere, and consults pre-2023 papers that make the same kind of claim to see how other authors worded them.}

\subsection{Corpus evidence and coarse-to-fine revision}
\label{sec:hierarchical_editor}
\label{sec:framework}

\begin{figure}[h]
\centering
\includegraphics[width=\linewidth]{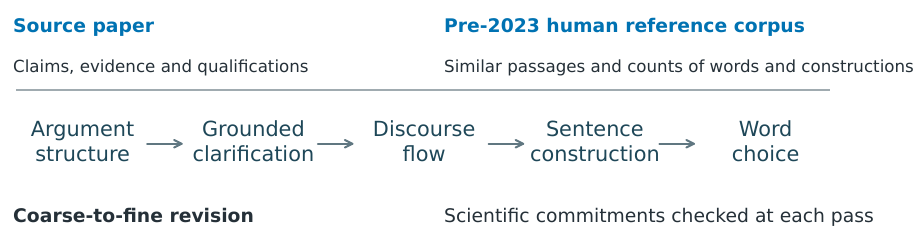}
\caption{Claims come from the source paper. Examples of how to word them come from the reference corpus.}\label{fig:editor_layers}
\end{figure}

\begin{figure}[h]
\centering
\phantomsection\label{passage:P007}\label{passage:P367}
\includegraphics[width=\linewidth,height=0.84\textheight,keepaspectratio,alt={Pangram assigns both complete passages a 100 percent AI fraction.}]{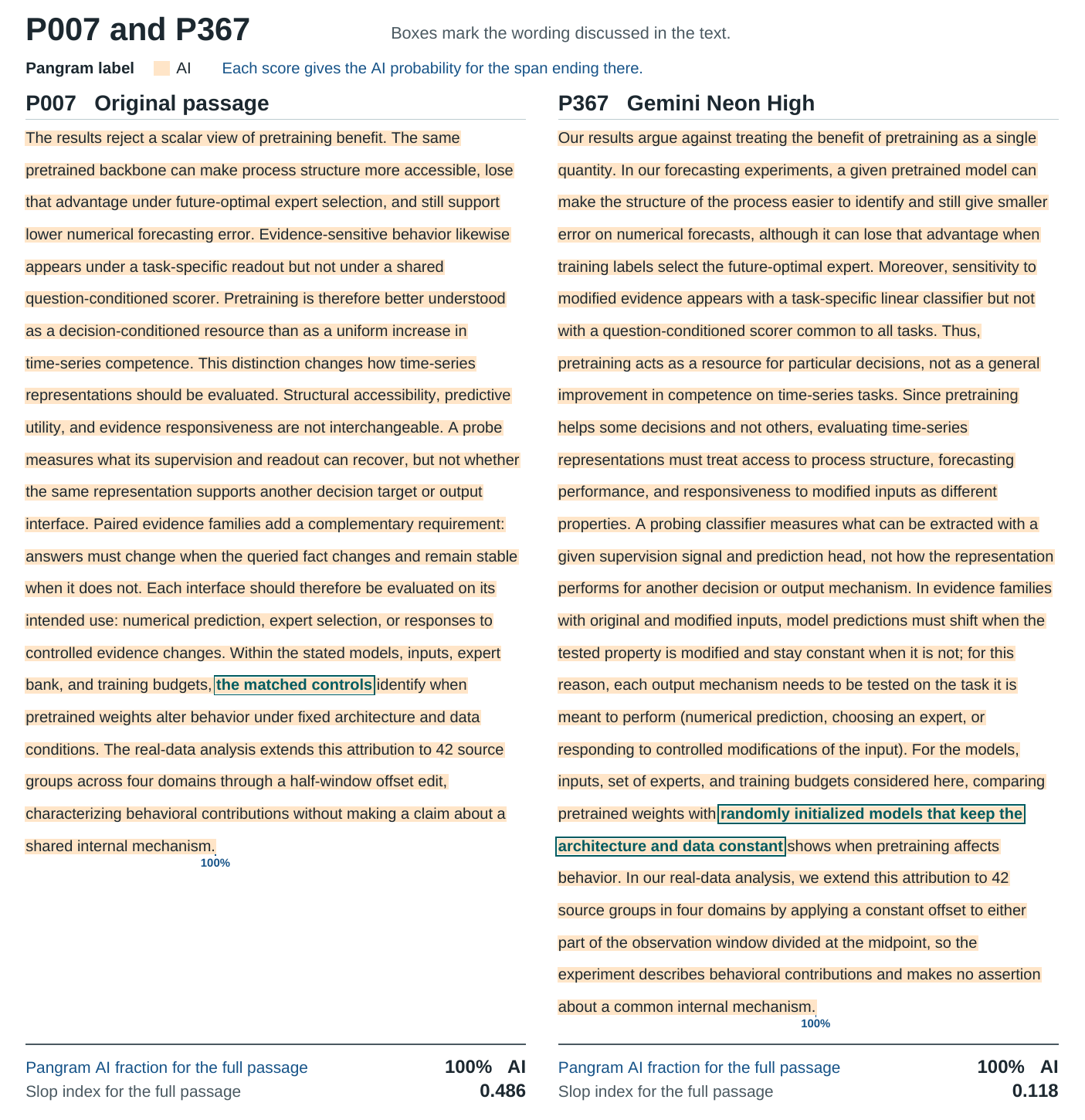}
\caption{Five-pass revision of \textsf{P007} into \textsf{P367} by Gemini Neon High, lowering the Slop Index from 0.486 to 0.118. See the \href{\passagepairurl}{individual drafts}.}\label{fig:P007-P367}
\end{figure}

\dontouch{\Deslopper revises completed passages through \emph{coarse-to-fine revision}, running five ordered passes from argument structure, grounded clarification, and discourse flow down to sentence construction and word choice while verifying scientific commitments at each step. Claims come from the source paper, and examples of how to word them come from pre-2023 papers in the reference corpus (Figure~\ref{fig:editor_layers}). In the revision of \passageid{P007} into \passageid{P367} (Figure~\ref{fig:P007-P367}), the first pass rewrites ``a scalar view'' as ``treating the benefit of pretraining as a single quantity'', and later passes keep this wording. The second pass, which draws on the full paper, replaces the unexplained phrase ``a half-window offset edit'' with a description of the edit, an offset applied to one side of the window midpoint.}

\dontouch{Before editing, the editor records the claims of the passage together with their conditions, and checks each pass against them. \passageid{P007} states that the pretrained weights were varied under fixed architecture and data, and \passageid{P367} retains both conditions. Appendix~\ref{app:contract} tests these checks on known changes of meaning.}

\clearpage
\subsection{Reviewer-flagged ICLR 2027 passages}
\label{sec:iclr_setup}

\begin{figure}[!htbp]
\centering
\includegraphics[width=\linewidth,alt={Pangram labels for 24 original passages and revisions by 11 models. Gemini Neon High received 17 Human labels, Gemini Helium High 15, and the originals 2.}]{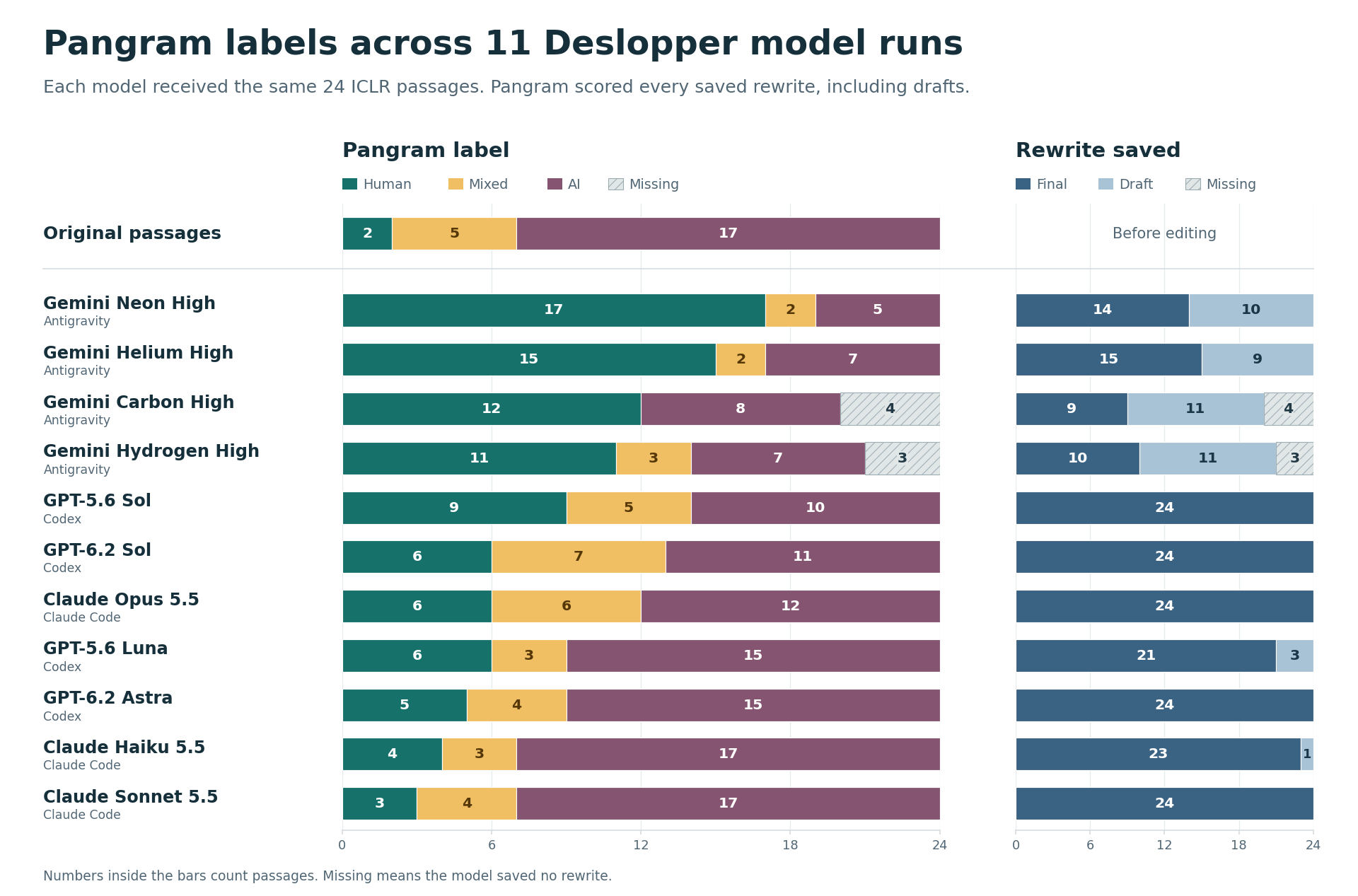}
\caption{Pangram labels for the original passages and the revisions from each editing model.}\label{fig:iclr24_model_labels}
\end{figure}

\dontouch{We use 24 passages, one per paper, from ICLR 2027 submissions whose reviewers flagged the prose as AI-like. We ran \Deslopper with 11 models on these passages (Figure~\ref{fig:iclr24_model_labels}). Pangram labeled 2 original passages Human, compared with 17 revisions by Gemini Neon High and 15 by Gemini Helium High.}

\begin{figure}[!htbp]
\centering
\includegraphics[trim=0 31bp 0 10bp,clip,width=\linewidth,alt={Mean Pangram AI fraction, Slop Index and fraction of text highlighted by GPTZero across 11 editing models.}]{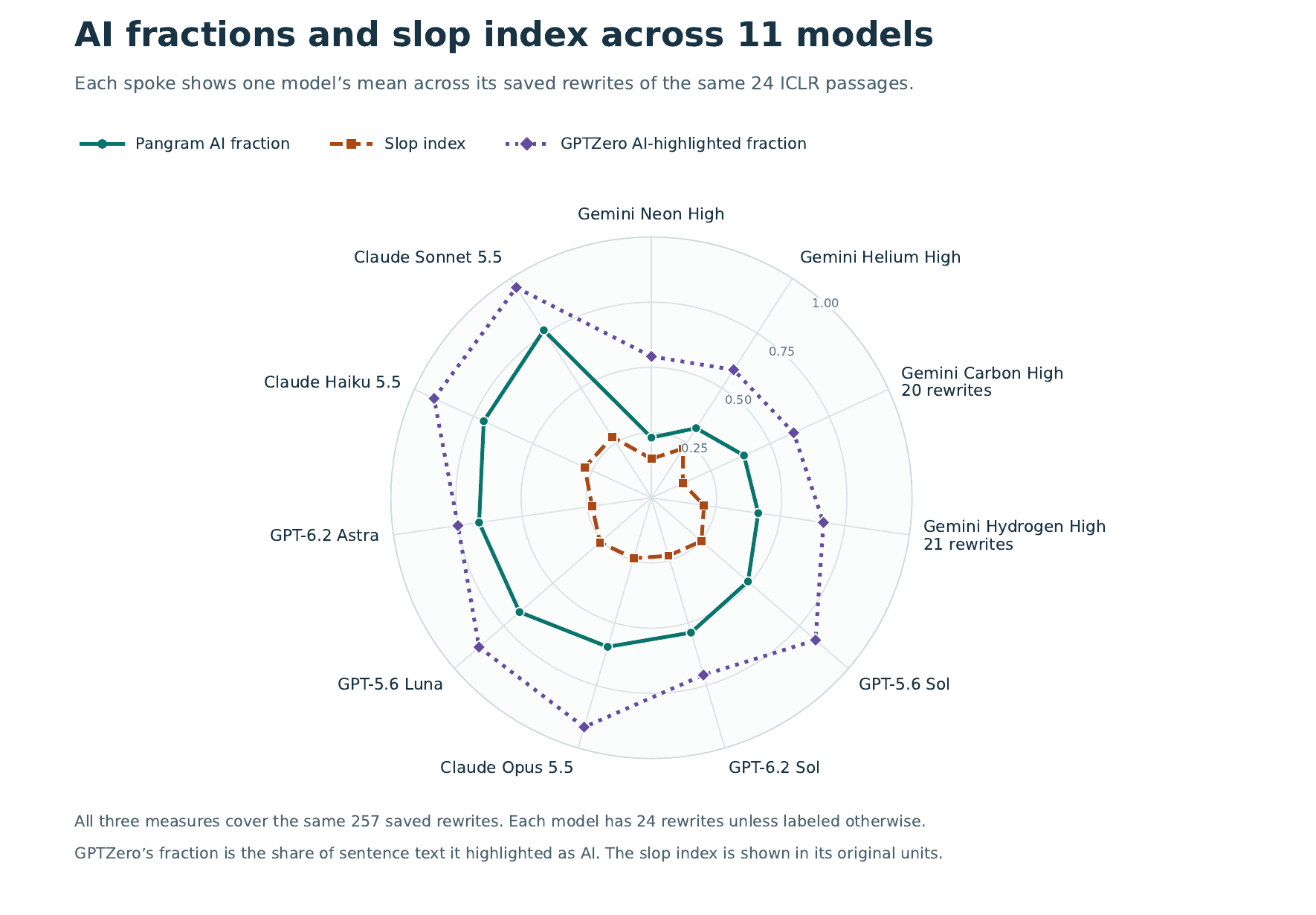}
\caption{Mean scores over each model's scored revisions. The GPTZero value of a passage is the number of non-whitespace characters in the sentences GPTZero highlighted as AI divided by the number in all its sentences.}\label{fig:iclr24_model_scores}
\end{figure}

\dontouch{The original passages had a mean Slop Index of 0.321. Among the models that revised all 24 passages, Gemini Neon High had the lowest mean Slop Index (0.149) and the lowest mean AI fractions from Pangram (23.1\%) and GPTZero (54.2\%). Gemini Carbon High had a mean Slop Index of 0.132 across its 20 revisions (Figure~\ref{fig:iclr24_model_scores}).}

\subsection{What changes inside a passage}
\label{sec:layer_findings}

\dontouch{This subsection examines two revisions in detail. The first reorganizes a passage without changing its claims. The second shows a change in meaning that the automated checks do not catch.}

\begin{figure}[H]
\centering
\includegraphics[width=\linewidth,height=0.84\textheight,keepaspectratio,alt={Pangram labels the original passage AI and the Neon revision Human.}]{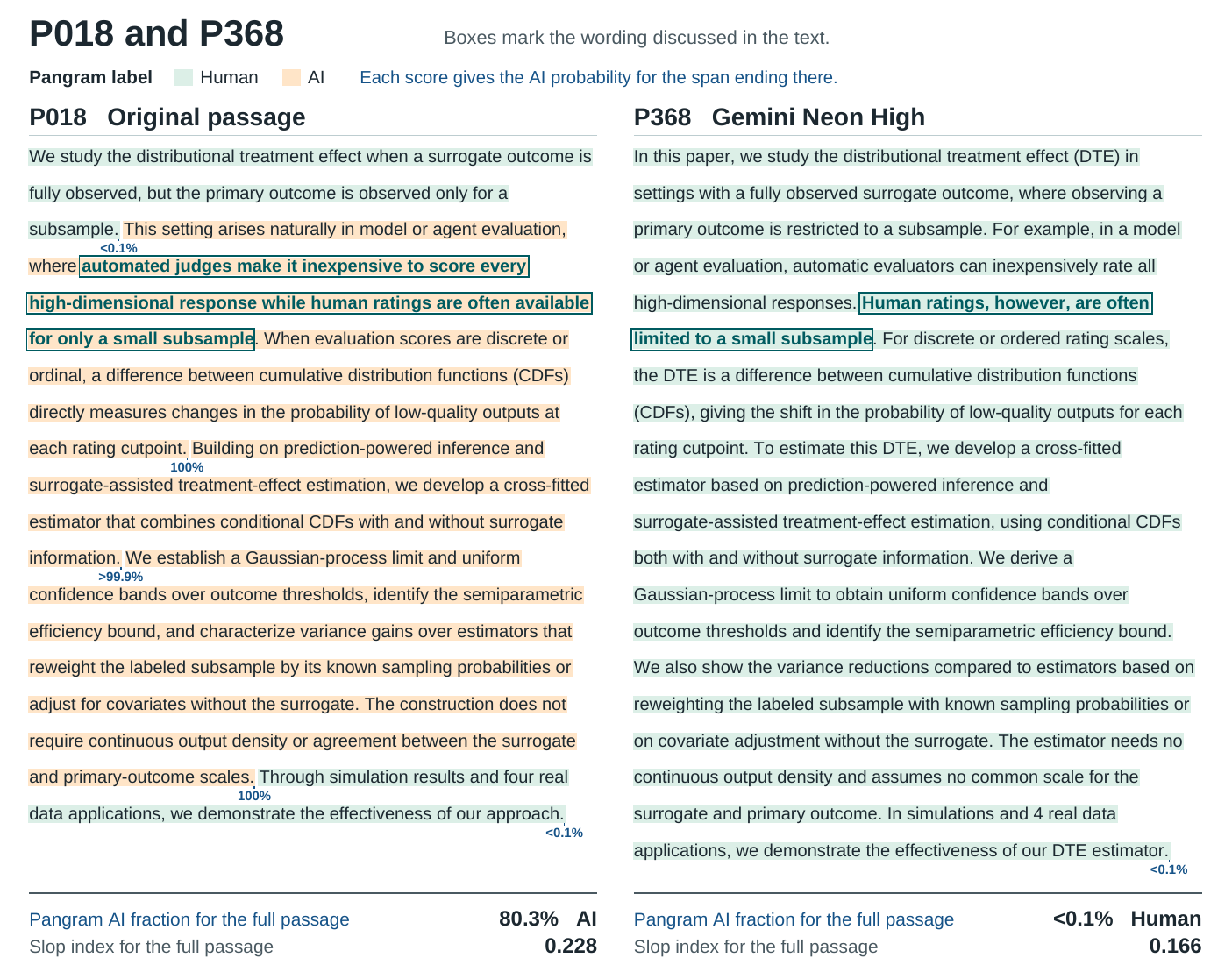}
\caption{\textsf{P018} and its revision \textsf{P368}. Pangram labels the passage on the left AI and the passage on the right Human.}\label{fig:P018-P368}\label{passage:P018}\label{passage:P368}
\end{figure}

\dontouch{\passageid{P018} introduces an estimator for settings in which a surrogate outcome is observed for every unit but the primary outcome only for a subsample. It motivates the setting with model evaluation, where automated judges can score every response cheaply but human ratings exist for only a few. The original states both sources of ratings in one long sentence and adds the human ratings as a trailing clause, ``while human ratings are often available for only a small subsample''. The revision \passageid{P368} gives each source its own sentence. The first says that automatic evaluators can inexpensively rate all responses, and the second reads ``Human ratings, however, are often limited to a small subsample''. The contrast that motivates the estimator is now marked by its own sentence and an explicit connective, and both claims are unchanged. Pangram labels the original AI and the revision Human (Figure~\ref{fig:P018-P368}).}

\dontouch{\passageid{P040} contains the authors' disclosure about how they generated synthetic datasets and proved mathematical claims. The original states that they ``did not use generative AI''. The revision \passageid{P369} states that they ``did not rely on generative AI'' (Figure~\ref{fig:P040-P369}, Appendix~\ref{app:fullpassages}). The first statement says that generative AI played no part. The second allows that it was used but was not essential. The automated checks compare numbers, names, negations and citations, and the negation is still present, so the revision passes them even though the disclosure is weaker. The Slop Index of the revision is lower, 0.186 compared with 0.422, so a lower index does not by itself show that a revision preserved the claims.}

\section{\texorpdfstring{Conclusion and future work}{Conclusion and future work}}
\label{sec:conclusion}

\dontouch{We showed that black-box AI detectors give an author little guidance for revision. Their scores change after one-word edits, move for sentences that were not edited, and saturate for passages that differ widely in style. We defined slop as divergence from a reference corpus for a chosen domain and task, and introduced the Slop Index to measure it from interpretable linguistic features. \Deslopper uses the same features to revise completed passages through coarse-to-fine revision while checking the claims of the source. Pangram assigns \passageid{P007} and its revision \passageid{P367} the same 100\% AI fraction, whereas their Slop Indexes are 0.486 and 0.118, and the constructions behind that difference can be inspected. On passages from reviewer-flagged ICLR 2027 submissions, all 11 editing models lowered the mean Slop Index.}

\paragraph{Online editing.}
\dontouch{\Deslopper revises text after it is written. An editor with access to the generator can resample tokens, as in Antislop \citep{paech2026antislop}, or change activations, as in PASTA \citep{anand2026pasta}, and \citet{le2026synchronous} correct spelling and punctuation from the generated text alone. A small editing model that revises scientific prose during generation would extend this work. Comparing it with the post-hoc editor would measure how much delay is needed to reach a comparable Slop Index while keeping the conditions the authors attach to their results.}

\paragraph{Reader comprehension.}
\dontouch{\citet{guo2026plain} found that readers rated human-written and LLM-generated medical summaries similarly but answered more comprehension questions correctly about the human summaries. A similar study can randomly assign readers \passageid{P007} or \passageid{P367} and ask whether pretraining can still lower forecasting error after it no longer helps with expert selection, a question both passages answer. Repeated across papers, the study tests whether lowering the Slop Index improves readers' understanding of the claims.}

\bibliographystyle{plainnat}
\bibliography{references, tools, datasets}

\appendix
\section{Sources of the quotations in Figure~\ref{fig:motivation}}
\label{app:quotes}

{Figure~\ref{fig:motivation} quotes readers who object to slop. This table gives the source of each quote.\par}

Readers raised these objections in public discussions of writing. The two reviewer quotations appear in official ICLR 2027 reviews. We omit paper numbers and reviewer identities.

\begin{table}[h]
  \centering
  \scriptsize
  \begin{tabular}{p{0.20\textwidth}p{0.13\textwidth}p{0.56\textwidth}}
    \toprule
    Speaker & Date & Source \\
    \midrule
    Paul Graham & 7 Apr 2024 & \url{https://x.com/paulg/status/1777030573220933716} \\
    Bret Taylor & 15 Jul 2026 & LinkedIn post \citep{taylor2026emdash} \\
    Andrej Karpathy & 2 Oct 2026 & \url{https://x.com/karpathy/status/2105819303471976479} \\
    Simon Willison & 8 May 2024 & \url{https://simonwillison.net/2024/May/8/slop/} \\
    Ted Chiang & 31 Aug 2024 & The New Yorker, ``Why A.I. Isn't Going to Make Art'' \\
    Ethan Mollick & 21 Dec 2026 & \url{https://x.com/emollick/status/2135138871445000215} \\
    Nathan Baschez & 23 Dec 2026 & \url{https://x.com/nbaschez/status/2135605165726335475} \\
    Dmitry Rybin & 22 Nov 2026 & \url{https://x.com/DmitryRybin1/status/2124420413166137452} \\
    Ben Dickson & 22 Dec 2026 & \url{https://x.com/bendee983/status/2135265604328145211} \\
    Anonymous reviewer & Oct 2026 & Official ICLR 2027 review on OpenReview \\
    Anonymous reviewer & Oct 2026 & Official ICLR 2027 review on OpenReview \\
    \bottomrule
  \end{tabular}
\end{table}

\section{How Detectors Respond to Edits and Repeated Rewrites}
\label{app:open_detector_fragility}
\label{app:blackbox_ablations}
\label{app:XXX}

{This section gives the evidence behind the minimal-edit instability and cross-sentence spillover discussed in Section~\ref{sec:detectors}. In Figure~\ref{fig:P001-P002}, the only difference between \passageid{P001} and \passageid{P002} is replacing “use” with “employ”. We compare the scores of the two complete passages and also the scores of the words around the substitution.\par}

\subsection{Controlled one-token and one-mark changes}

{We drew on reviewer-flagged ICLR submissions and revisions of them to find eight passages for each of the three Pangram labels (AI, Mixed and Human). In eight passages we changed one vocabulary word, in eight one punctuation mark and in eight one discourse marker. For each passage we made two separate edits, one using the replacement that authors of pre-2023 papers used and one chosen without looking at those papers, giving 48 edits in total. The second edit tells us whether an effect comes from using the pre-2023 papers or follows from any one-word change. Numbers, names, citations, negations, modal verbs and quantifiers remained the same in every edit.\par}

\begin{table}[h]
  \centering
  \small
  \caption{ Change in a complete passage score (Pangram AI fraction or GPTZero AI score) and label after one word or punctuation mark is replaced. Differences from the original score are given in absolute value.}
  \label{tab:single_token_sensitivity}
  \setlength{\tabcolsep}{3pt}
  \begin{tabular}{p{0.13\textwidth}p{0.20\textwidth}p{0.04\textwidth}p{0.18\textwidth}p{0.13\textwidth}p{0.08\textwidth}}
    \toprule
    Detector & {Replacement} & \(n\) & Median absolute change & Maximum change & Label changes \\
    \midrule
    Pangram 4.1 & {Word from pre-2023 papers} & 24 & 0.00000007 & 0.464 & 3 \\
    Pangram 4.1 & {Other word} & 24 & 0.00000007 & 0.599 & 2 \\
    GPTZero & {Word from pre-2023 papers} & 24 & 0.000000 & 0.000 & 0 \\
    GPTZero & {Other word} & 24 & 0.000000 & 0.000 & 1 \\
    \bottomrule
  \end{tabular}
\end{table}

{Pangram had already placed most AI and Human passages at the top or bottom of its scale, so the median changes in Table~\ref{tab:single_token_sensitivity} are close to zero. Every passage originally labeled AI or Human kept that label after both edits. All five Pangram label changes occurred among the eight Mixed passages, where Pangram sometimes moved the label to Human and sometimes to AI, whether or not the replacement came from pre-2023 papers. So the replacement made no difference. What changed the label was how close the passage already was to a label boundary.\par}

{We next checked cross-sentence spillover, that is, whether the text we did not edit received a different score. Pangram splits each passage into text windows and assigns a label and probability to each window. Across 90 pairs of windows whose text remained exactly the same before and after an edit, seven received different Pangram labels and 62 received different probabilities (Figure~\ref{fig:P005-P006}). Under GPTZero, across 376 sentences whose text remained exactly the same, 270 received a different probability, with a median absolute change of 0.000245, while the same sentences remained highlighted (Figure~\ref{fig:P003-P004}). These changes are not random, because submitting the same complete passage again without an edit reproduced all 57 Pangram results and all four GPTZero results.\par}

{We asked whether detectors we trained ourselves behave in the same way. We ran the same check on two span detectors we trained to imitate Pangram, a soft conditional random field and a staged model. Every span whose text remained the same received a different probability, in all 310 comparisons for the soft conditional random field and all 74 for the staged model, with largest changes of 0.060 and 0.029 respectively. Every span kept its label. Our own span detectors therefore also show spillover, although the changes are small.\par}

{Finally, we scored the same 48 pairs of passages with Antislop and \Deslopper, which Section~\ref{sec:detectors} describes as stable under minimal edits. The Slop Index of these passages ranged from 0.010 to 0.463, with a median absolute change of 0.00423 and a maximum of 0.02932 for \passageid{P042} and \passageid{P068}. Antislop counts weighted occurrences from its word list per 1,000 words. It gave the same count after 45 of the 48 edits, with a largest change of 7.41 for \passageid{P043} and \passageid{P069}.\par}

{Taken together, a one-word edit can move a Mixed passage to either label, and it changes the scores of sentences the author never touched. A highlighted span from Pangram or GPTZero therefore does not tell the author which words to revise. The Slop Index and Antislop changed little under the same edits.\par}

\subsection{Black-box search and local surrogate models}
\label{app:local_surrogate_search}

{If a detector score were a reliable target, an author could search for an editing instruction that lowers it and then reuse that instruction. We asked an LLM to rewrite five passages 40 times, combining six editing choices in the instructions, and scored each rewrite with Pangram. One rewrite of \passageid{P331} was labeled Human by Pangram. When we gave the same instruction 20 more times, each run produced a different rewrite and Pangram labeled none of them Human.\par}

{Querying Pangram for every edit is costly, so we also tried to distill Pangram into detectors we could run on our own machines, training them on texts that Pangram had already scored. Successful distillation was not trivial to achieve. Across 50 rewrites of passages from 25 papers, the correlation between Pangram and the distilled model's scores was close to zero. Neither searching against Pangram nor a distilled version of it told an author reliably which edit would lower the score.\par}

%
\subsection{How AI detectors rely on a single mark}
\label{sec:gen_disc}


{Section~\ref{sec:related} notes that trained AI detectors can rely on surface shortcuts in their training data. A detector that depends on one mark would tell an author to change that mark and nothing else. Here we test how much a detector relies on a single word or formatting mark rather than on the rest of the text. We compare classifiers that model each class separately (naive Bayes and shared-covariance Gaussian) with classifiers trained directly to separate the two classes (logistic regression, gradient boosting, RoBERTa-base and DeBERTa-v3-base).\par}

{In the first test, we inserted the invented token \texttt{[zqx]} into 99\% of the LLM-generated passages and 1\% of the human-authored passages in the training set, so a rule labeling any passage with \texttt{[zqx]} as LLM-generated would be right 99\% of the time in either class. On papers held out from training, we tested each detector first with those same proportions and then with the association reversed, placing \texttt{[zqx]} in 99\% of the human-authored passages and 1\% of the LLM-generated ones. We repeated the same experiment using a long dash and using a heading in place of \texttt{[zqx]}.\par}

\begin{table}[t]
  \centering
  \caption{ Decrease in AUROC when the association between a single mark and the class label is reversed at test time. A larger drop means the detector relied more on that single mark. The first column uses the invented word \texttt{[zqx]}. Human false positives give the share of human-authored papers from 2018 and 2022 falsely flagged as LLM-generated, and ICLR AUROC scores how well each detector ranks ICLR papers, taking the reviewers' judgments as labels.}
  \label{tab:gen_vs_disc}
  \small
  \resizebox{\linewidth}{!}{%
  \begin{tabular}{lccccc}
    \toprule
    Detector & Nonword & Long dash & Heading & Human false positives & ICLR AUROC \\
    \midrule
    Word naive Bayes & 0.007 & 0.013 & 0.009 & 3.3\% / 3.1\% & 0.724 \\
    Gaussian naive Bayes & 0.123 & 0.037 & n/a & 4.7\% / 5.0\% & 0.787 \\
    Shared-covariance Gaussian & 0.980 & 0.141 & n/a & 0.5\% / 0.8\% & 0.795 \\
    Feature logistic regression & 0.818 & 0.158 & n/a & 2.4\% / 2.3\% & 0.765 \\
    Gradient boosting & 0.841 & 0.326 & n/a & n/a & n/a \\
    Word logistic regression & 0.164 & 0.208 & 0.165 & 9.6\% / 9.3\% & 0.688 \\
    RoBERTa-base & 0.143 & 0.155 & 0.177 & 3.1\% / 3.6\% & 0.715 \\
    DeBERTa-v3-base & 0.213 & 0.186 & 0.220 & 7.1\% / 7.3\% & 0.660 \\
    \bottomrule
  \end{tabular}}
\end{table}

{In Table~\ref{tab:gen_vs_disc}, a correct ranking puts an LLM-generated passage above a human-authored passage, and AUROC is the fraction of pairs ranked correctly, counting half for a tie. RoBERTa-base ranked passages best before reversal. After reversal, word logistic regression dropped by at least 0.164 in AUROC on every mark, whereas word naive Bayes dropped by at most 0.013. Word naive Bayes, which models the words of each class separately, relied far less on the inserted mark than the classifiers trained to separate the classes.\par}

{We next tested whether training only on human-authored text, without LLM-generated examples, avoids this problem. This is the setting of an author who has a reference corpus of human writing and no LLM-generated examples. We trained five detectors on 200 human-authored text windows alone. At a 5\% false-positive rate, the best found only 21.8\% of the LLM-generated windows, whereas giving logistic regression 200 LLM-generated windows as well raised detection to 78.4\%. Adding a dash to the test passage lowered AUROC by at most 0.045 for the five detectors trained only on human-authored text, yet one of them still flagged an extra 41.8 percentage points of human-authored text. Even a small change in ranking can cause a large shift in how many passages cross a fixed decision cutoff.\par}

\section{Style differences by collection, subject and period}
\label{app:forensics}
\label{app:forensics_aux}

{This section gives the details behind Section~\ref{sec:forensics}. It shows which linguistic features differ between LLM-generated and human-authored texts, whether those features mostly describe the subject of a paper, how writing changed after 2022, and how the features combine into the Slop Index.\par}

\begin{figure}[tbp]
\centering
\includegraphics[width=\linewidth]{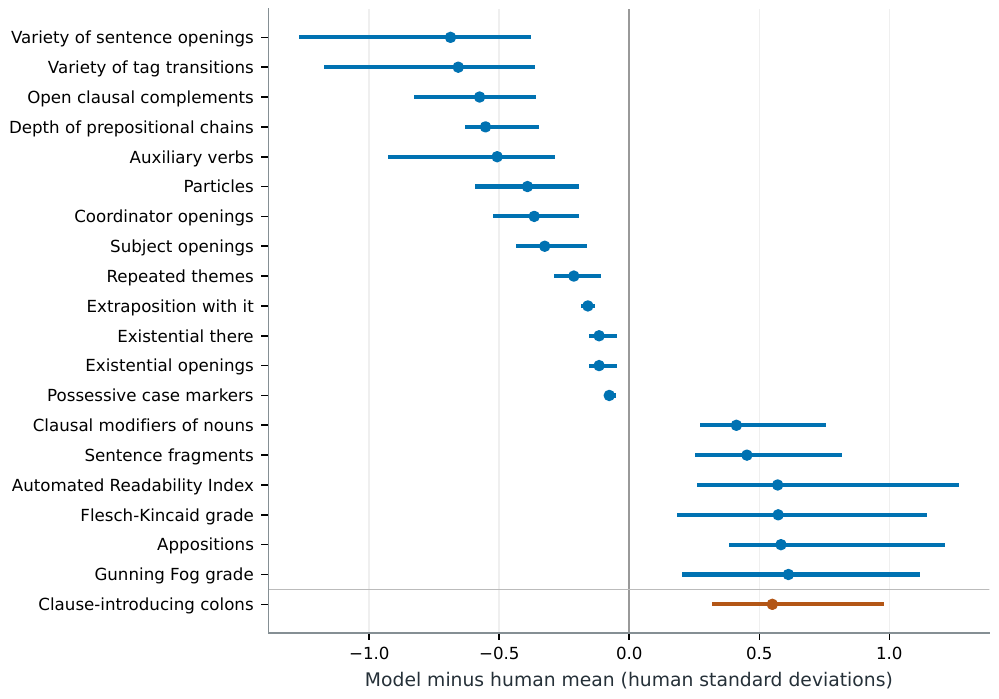}
\caption{For each feature, the dot gives the median model-minus-human difference over 43 comparisons and the line covers the middle half. The 19 rows above the divider agree in sign in at least 39 comparisons. Clause-introducing colons agree in 38.}\label{fig:forensics_main}
\end{figure}

{We compared each of the 43 datasets of LLM-generated texts in Collection~1 with human-authored texts. For 4 datasets we used the corresponding human-authored texts, and for the other 39 we used the average of the 8 human-authored datasets, giving each dataset equal weight. Of the 158 Collection~1 linguistic features outside the discourse-tree category, 19 differed in the same direction in at least 39 of the 43 comparisons. Figure~\ref{fig:forensics_main} shows the size of those differences in human standard deviations after adjustment for text length. These 19 features are the differences between LLM-generated and human-authored texts that repeat across datasets. Sentence openings, the example in Section~\ref{sec:forensics}, are among them.\par}

The \href{\featuretableurl}{online table} defines all 177 features.

The measurements use spaCy \citep{honnibal2020spacy}, Stanza \citep{qi2020stanza}, fastcoref \citep{otmazgin2022fcoref}, NLTK \citep{bird2009nltk}, textstat \citep{textstat}, wordfreq \citep{speer2022wordfreq}, Pyphen \citep{pyphen}, and NetworkX \citep{hagberg2008networkx}.

\begin{table}[t]
\centering
\footnotesize
\caption{ From 326 linguistic features to the 177 retained in Collection~1. We assigned each feature by hand to one of the rows below and retained only features of editable form.}
\label{tab:feature_funnel}
\begin{tabular}{>{\raggedright\arraybackslash}p{0.27\textwidth}r>{\raggedright\arraybackslash}p{0.50\textwidth}}
\toprule
Step & Measurements & What it holds or removes \\
\midrule
All linguistic features & 326 & \\
\midrule
Editable form & 220 & how a text is written: syntax, clause types, punctuation roles, rhythm, readability, sentence openings, connectives, cohesion, vocabulary richness and discourse relations \\
Protected content & 25 & what a rewrite must keep: numbers and units, modality and certainty, negation, citations, attribution, agency, causal and contrast words \\
Topical content & 20 & what the text is about: named entities, noun density, technical noun compounds, topic chains \\
Length & 3 & text length, adjusted for separately \\
Excluded & 58 & {features with too few usable values, features that return several values per text, and checks on the software} \\
\midrule
Value for at least 80\% of texts and more than 5 distinct values & 193 & removes 27 editable-form measurements: dependency-label rates with the Universal Dependencies label set, covered by the spaCy label rates (22); phonetic measures (alliteration, stress-pattern entropy) (3); synonym switching (1); number of separate pieces of the word graph (1) \\
Not a topic proxy (Table~\ref{tab:topic_proxies}) & 177 & removes 16 measurements that topic words predict well \\
\bottomrule
\end{tabular}
\end{table}

\begin{table}[t]
\centering
\footnotesize
\caption{ We removed 16 of the 193 editable-form features from Table~\ref{tab:feature_funnel} because they mostly reflect what a text is about rather than how it is written. A regression on 100 latent semantic components of the TF-IDF matrix, which represent the words a text uses, predicts each removed feature with held-out \(R^2 \geq 0.5\), using cross-validation folds that keep each dataset and prompt cluster together. Among the 158 retained features outside the discourse-tree category, the largest \(R^2\) was 0.498.}
\label{tab:topic_proxies}
\begin{tabular}{llr}
\toprule
Feature & Theme & Held-out \(R^2\) \\
\midrule
\texttt{syllables\_\allowbreak{}per\_\allowbreak{}word} & Rhythm and readability & 0.73 \\
\texttt{readability\_\allowbreak{}coleman\_\allowbreak{}liau\_\allowbreak{}index} & Rhythm and readability & 0.68 \\
\texttt{polysyllable\_\allowbreak{}share} & Rhythm and readability & 0.68 \\
\texttt{mean\_\allowbreak{}word\_\allowbreak{}length} & Word choice & 0.68 \\
\texttt{pos\_\allowbreak{}pron\_\allowbreak{}per100} & Syntax and clause structure & 0.67 \\
\texttt{readability\_\allowbreak{}dale\_\allowbreak{}chall\_\allowbreak{}readability\_\allowbreak{}score} & Rhythm and readability & 0.65 \\
\texttt{common\_\allowbreak{}word\_\allowbreak{}share} & Word choice & 0.62 \\
\texttt{finite\_\allowbreak{}past\_\allowbreak{}share} & Syntax and clause structure & 0.62 \\
\texttt{pos\_\allowbreak{}trigram\_\allowbreak{}entropy} & Syntax and clause structure & 0.61 \\
\texttt{zipf\_\allowbreak{}mean} & Word choice & 0.59 \\
\texttt{net\_\allowbreak{}dep\_\allowbreak{}graph\_\allowbreak{}density} & Syntax and clause structure & 0.58 \\
\texttt{readability\_\allowbreak{}flesch\_\allowbreak{}reading\_\allowbreak{}ease} & Rhythm and readability & 0.57 \\
\texttt{seq\_\allowbreak{}sentlen\_\allowbreak{}entropy} & Rhythm and readability & 0.57 \\
\texttt{wordfreq\_\allowbreak{}oov\_\allowbreak{}share} & Word choice & 0.55 \\
\texttt{finite\_\allowbreak{}present\_\allowbreak{}share} & Syntax and clause structure & 0.55 \\
\texttt{dep\_\allowbreak{}nsubj\_\allowbreak{}per100} & Syntax and clause structure & 0.50 \\
\bottomrule
\end{tabular}
\end{table}

\subsection{Separating linguistic style from paper subject}
\label{sec:style_meaning}
\label{sec:pca}

{The Slop Index assumes that linguistic features describe how a text is written more than what it is about. SciHRA lets us test this, because its three abstracts of each paper share the same subject.\par}

{SciHRA contains three abstracts for each paper, the authors’ abstract, a GPT-4o revision of it, and an abstract GPT-4o generated after seeing the full paper \citep{naguleswaran2025scihra}. Across 2,823 papers in 11 fields, this gives 8,469 abstracts. Here we use the 1,014 length-adjusted style features that pass the coverage and topic screens on SciHRA itself, a different set from the 177 features of Collection~1. To represent meaning we use BGE-small-en-v1.5 sentence embeddings \citep{xiao2023cpack}. We compute principal components separately for the style features and for the meaning embeddings.\par}

\begin{figure}[t]
  \centering
  \includegraphics[width=\textwidth]{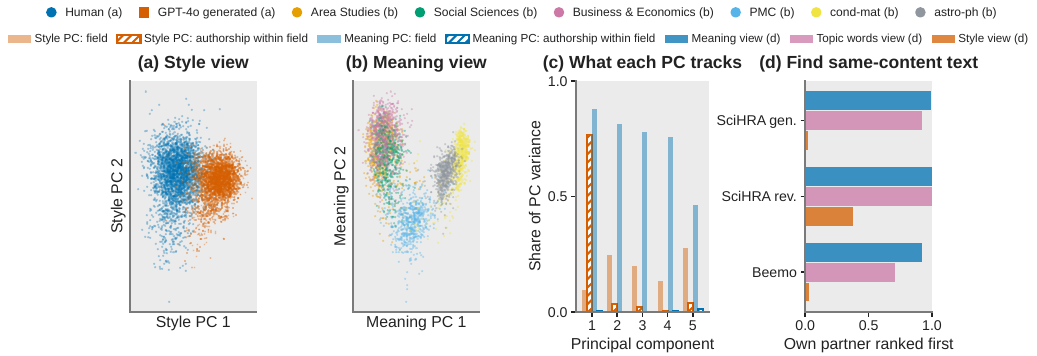}
  \caption{Principal components of style and meaning in 8,469 SciHRA abstracts. The right-hand panels give the variation explained and the rate of retrieving an abstract about the same paper.}
  \label{fig:scihra_pca}
\end{figure}

{Take a human-authored abstract and search for its paper among the 2,823 abstracts generated from full papers. Picking the nearest meaning embedding finds the right paper 99.1 percent of the time, whereas picking the nearest style vector finds it 2.3 percent of the time. Recognizing the same paper by style is easier when GPT-4o revised the human-authored abstract, succeeding 37.7 percent of the time (Table~\ref{tab:views}). In Figure~\ref{fig:scihra_pca}, research fields separate along the first meaning component, while human-authored and GPT-4o abstracts separate within each field along the first style component.\par}

{Field accounts for 88 percent of the first meaning component. Within a field, knowing whether a human or GPT-4o wrote the abstract accounts for 77 to 78 percent of the first style component. The two representations share some information, but far less than two halves of the style features share with each other. When we predict style features from meaning components, the median held-out \(R^2\) is 0.14, and in the reverse direction it is 0.17, compared with 0.69 when predicting one half of the style features from the other. The style features therefore say little about what a paper is about, and a great deal about whether a human or GPT-4o wrote the abstract, even when the subject is the same.\par}

\begin{table}[tbp]\centering\small
\caption{For each human abstract, the first two columns ask whether the nearest GPT-4o abstract concerns the same paper (one of 2,823). The last two give AUROC for distinguishing human from GPT-4o abstracts on papers held out from training. “Generated” starts from the full paper and “Revised” starts from its human abstract.}\label{tab:views}
\begin{tabular}{lrrrr}\toprule
 & \multicolumn{2}{c}{{Same-paper retrieval}} & \multicolumn{2}{c}{{Human vs.\ GPT-4o AUROC}} \\
\cmidrule(lr){2-3}\cmidrule(lr){4-5}
Representation & Generated & Revised & Generated & Revised \\ \midrule
Style components & 2.3\% & 37.7\% & 0.997 & 0.967 \\
Meaning embeddings & 99.1\% & 100.0\% & 0.796 & 0.607 \\
Topic words & 92.0\% & 99.8\% & 0.992 & 0.847 \\
\bottomrule\end{tabular}\end{table}

{SciHRA also lets us hold the paper and the model fixed and change only the task. Consider \emph{-ing} phrases at the ends of sentences. Relative to the human-authored abstracts, GPT-4o used them 1.69 human standard deviations more often when generating an abstract from the full paper and 1.05 more often when revising the human-authored abstract. The same model writes differently for different tasks, which is why the reference corpus is chosen for a domain and task.\par}

\subsection{Population shifts after 2022}
\label{sec:era}
\begin{figure}[t]
  \centering
  \includegraphics[width=\linewidth]{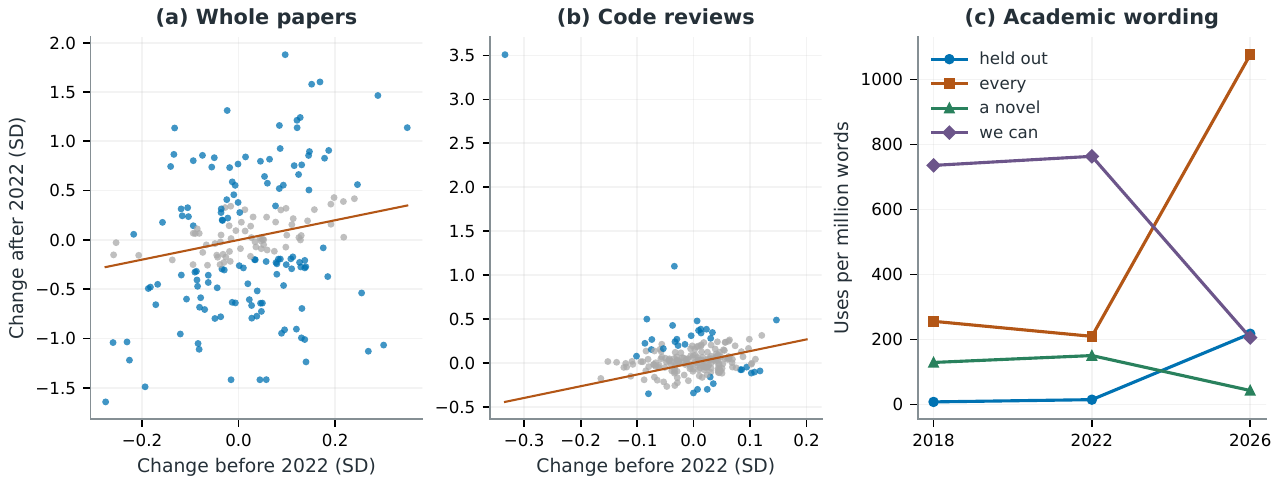}
  \caption{Each point in the first two plots is a group of related measurements. A point on the diagonal would have continued at its earlier annual rate of change. Blue points passed the bootstrap test after correction for multiple comparisons. The last plot gives the word and phrase counts in whole papers.}
  \label{fig:era_combined}
\end{figure}

{The Slop Index takes paragraphs from 2022 papers as its reference. This choice assumes that writing changed more after 2022 than before. To judge the size of the change in writing from 2022 to 2026, we compare it with the change over the preceding interval, from 2018 to 2022 for arXiv papers and from 2019 to 2022 for code reviews of open-source projects (Figure~\ref{fig:era_combined}).\par}

%
\paragraph{Whole arXiv papers.} {For this comparison we used the body text of 1,762 arXiv papers in six fields (computational linguistics, machine learning, computer vision, statistical methodology, cosmology and neuroscience). We took about 100 papers per field first posted between August and November in each of 2018, 2022 and 2026. The papers contain 9.4 million words of text, excluding mathematics, tables, figures, citations, bibliographies and appendices. For each group of related linguistic features, we subtracted the 2018 to 2022 change from the 2022 to 2026 change, in units of the 2022 standard deviation. A value near zero means writing kept changing at its earlier rate. We averaged over fields, with bootstrap intervals and a correction for multiple comparisons. The median group moved by 0.08\sd{} in absolute value between 2018 and 2022, compared with 0.34\sd{} between 2022 and 2026. There were 76 groups with a change larger than half a standard deviation from 2022 to 2026 and none from 2018 to 2022.\par}

{Single expressions show the same change. Occurrences of “rather than” rose from 169 per million words in 2022 to 1,154 in 2026, and semicolons rose from 1,500 to 2,920 per million words.\par}

\paragraph{Code reviews.} {For code reviews we used 14 open-source projects. A pull request enters the text comparison if someone other than its author reviewed it. This gave 1,623 pull requests in 2019, 1,613 in 2022 and 1,580 in August through November 2026 (4,816 in all). We removed bot comments and masked code, diffs, quotations and identifiers. In Figure~\ref{fig:era_combined} we extend the 2019 to 2022 rate of change to predict each feature group in 2026. Markdown headings were 3.98\sd{} above that projection, while bold text, numbered lists and bullet lists were 1.15, 0.48 and 0.36\sd{} above it respectively. The number of sampled pull requests that nobody other than the author reviewed also rose, from 579 in 2019 and 994 in 2022 to 2,232 in 2026. In both papers and code reviews, writing changed more from 2022 to 2026 than in the years before, which supports taking pre-2023 text as the reference.\par}

\clearpage
\subsection{How the linguistic features contribute to the Slop Index}
\label{app:score_weights}

{
{This subsection gives the length adjustment, feature filtering, grouping and evaluation details behind the Slop Index in Equations~\eqref{eq:linguistic-feature-selection} and~\eqref{eq:slop-index}. It also reports how the Slop Index changed from 2018 to 2022 and from 2022 to 2026.\par}

{For the Collection~1 selection rule in Equation~\eqref{eq:linguistic-feature-selection}, we adjust each linguistic feature for text length so that longer and shorter texts are comparable. Let \(x_{ij}\) denote feature \(j\) in text \(i\) and \(\ell_i=\log(1+n_i)\), where \(n_i\) is the word count. We fit a quadratic curve \(\widehat m_j(\ell)=\alpha_j+\beta_j\ell+\gamma_j\ell^2\) on human-authored texts. Dividing the residual by its standard deviation \(s_j\) on those human-authored texts and clipping to \([-8,8]\) gives the standardized target for ridge regression,
\[
  y_{ij}=\operatorname{clip}_{[-8,8]}\!\left(\frac{x_{ij}-\widehat m_j(\ell_i)}{s_j}\right).
\]
Clipping keeps a few extreme values from dominating the fit. We set \(y_{ij}=0\), the length-adjusted average of the human-authored texts, if \(x_{ij}\) is missing.\par}

%
{For the paragraph score in Equation~\eqref{eq:slop-index}, Collection~2 is split into two halves of 1,656 paragraphs from 414 papers each, using the first half to select and group features and reserving the second half for testing. We retained features observed in at least 80\% of the paragraphs in every field and year of the first half, and dropped nearly constant features whose residual standard deviation was below \(10^{-8}\) in the 2022 reference paragraphs of any field. We omitted the catch-all feature for unclassified sentence openings. Of the 162 remaining linguistic features, 143 fall into the first five categories of features in Table~\ref{tab:paragraph_score} and 19 into the discourse-tree category.\par}

{So that nearly identical features are not counted multiple times inside a category, we grouped correlated features within each category using Pearson correlations computed on the length-adjusted, standardized features from all three fields and years in the first half. Processing features in alphabetical order by name, we added each feature to the first existing group in which its absolute correlation with every member was at least 0.90, or started a new group if no group qualified.\par}

{On the papers in the second half reserved for testing, the mean Slop Index changed by \(-0.006\) from 2018 to 2022 (95\% interval \(-0.025\) to 0.011), and rose by 0.160 from 2022 to 2026 (95\% interval 0.139 to 0.181). Here we averaged paragraphs within papers and gave each field equal weight, computing intervals from 5,000 bootstrap draws of papers with replacement within each field and year. We also applied the same calculation to 116 public ICLR abstracts from each of the 2023 and 2027 submission cycles, using their December 2022 and December 2026 texts. The mean rose from 0.093 to 0.276, a difference of 0.183 (95\% interval 0.155 to 0.210, resampling abstracts within year). On held-out papers and on ICLR abstracts alike, the Slop Index changed little from 2018 to 2022 and rose after 2022.\par}\par}

\section{What trained editors preserved and lost}
\label{app:negative_models}

%
{Before building coarse-to-fine revision, we tested whether a trained rewriting model could keep the meaning of a scientific paragraph. We tried Optimus, a variational autoencoder built from transformers, and T5. Neither kept the meaning reliably, which is why \Deslopper does not use a trained rewriting model.\par}

{One Optimus input began “What bidirectional attention changes”, and the output began “What shoppers would buy”. Optimus compressed the entire paragraph into a single latent vector of numbers instead of keeping the original words visible, and none of its rewrites of 24 passages kept the original meaning.\par}

{With T5, we gave the editor the actual source words and replaced items such as numbers with placeholder tokens so they could not be altered. In one passage, the editor needed to reproduce 27 placeholders and returned only 23. Whenever placeholders were lost like this, the editor discarded the revision and returned the original text unchanged. That happened on 68 of 106 pairs in one configuration and on 72 of the same 106 pairs in the other. A trained rewriting model therefore either changed the meaning or, with this check, left most passages unchanged.\par}

%
\section{Testing the automated content contract on altered claims}
\label{app:contract}

{After each pass of coarse-to-fine revision, \Deslopper compares the revision with the source text, checking numbers, units, citations, equations and negations. We call this set of rule checks the content contract. This section asks how often it detects an altered claim.\par}

{We first deliberately altered claims in scientific sentences, either using words that appear in the rule lists of the contract or using other words outside those lists. The checks caught 4,555 of 4,558 alterations using words in the rule lists, but only 102 of 628 using other words. On a separate set of 381 alterations outside the rule lists, the checks rejected 62, flagged 309 for manual review by the author and accepted ten. On 660 researcher-labelled revisions of 60 scientific paragraphs, the checks rejected 77 percent of the revisions that researchers judged unacceptable, while keeping only 7 percent of the revisions researchers judged acceptable. The checks are strict. They detect almost every altered claim that uses words on their lists, and they hold back most revisions, acceptable or not.\par}

\clearpage
\section{Complete passages from the editing experiments}
\label{app:fullpassages}

\begin{figure}[!htbp]
\centering
\includegraphics[width=\linewidth,height=0.84\textheight,keepaspectratio,alt={\dontouch{\textcolor{teal!65!black}{\textbf{ StepSearch (Zheng et al., 2025) is trained with sub-question annotations generated by GPT-4o.}}}}]{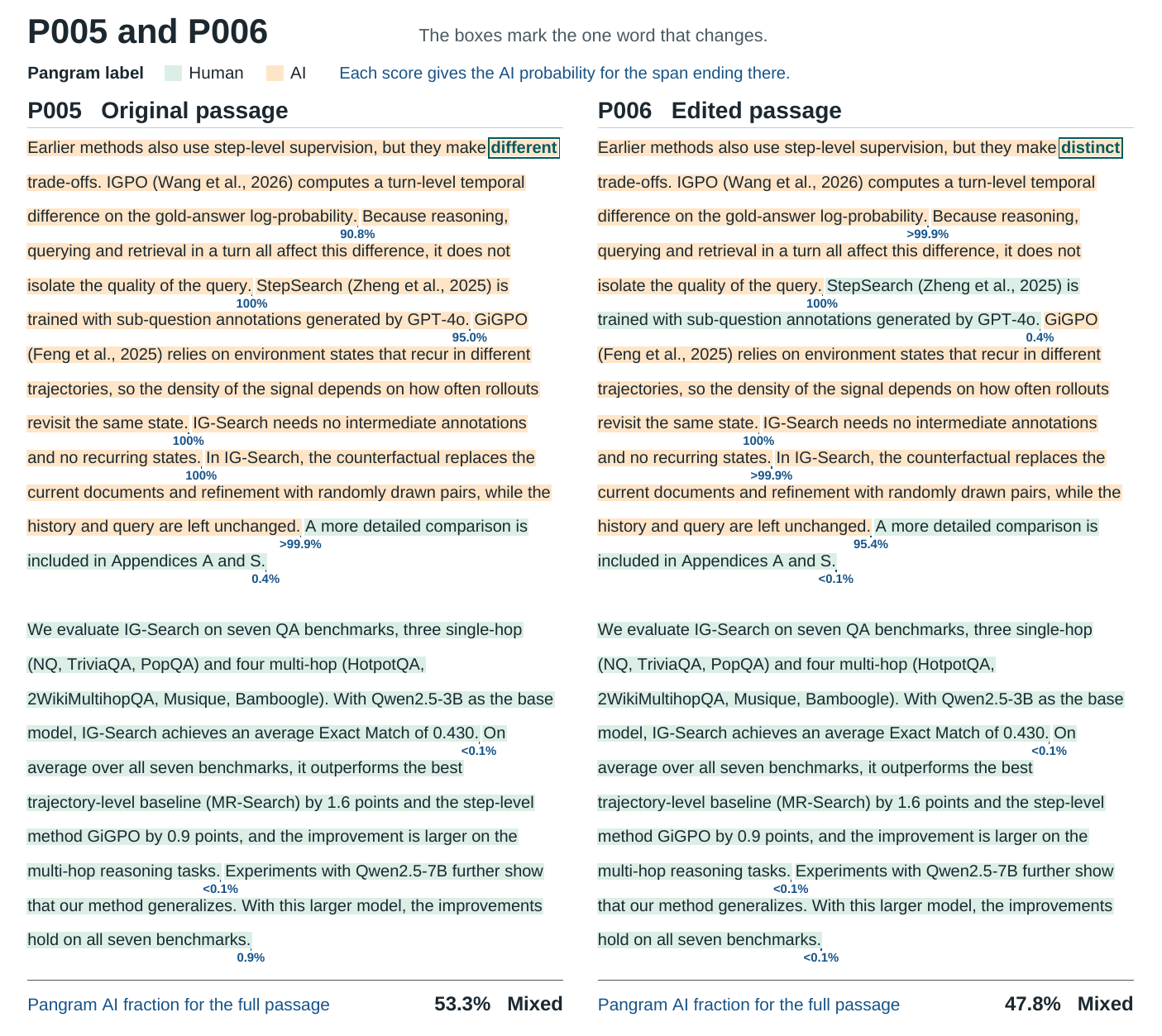}
\caption{ Look at “different trade-offs” in \passageid{P005} and “distinct trade-offs” in \passageid{P006}. The change in Pangram’s label occurs farther down the page. The sentence beginning “StepSearch (Zheng et al., 2025) is trained” is present in both versions. Pangram assigns it a 95.0\% AI probability in the first and 0.4\% in the second.}\label{fig:P005-P006}\label{passage:P005}\label{passage:P006}
\end{figure}

\begin{figure}[!htbp]
\centering
\includegraphics[width=\linewidth,height=0.84\textheight,keepaspectratio,alt={\dontouch{\textcolor{teal!65!black}{\textbf{We then ask how recurrent depth can be trained effectively and efficiently.}}}}]{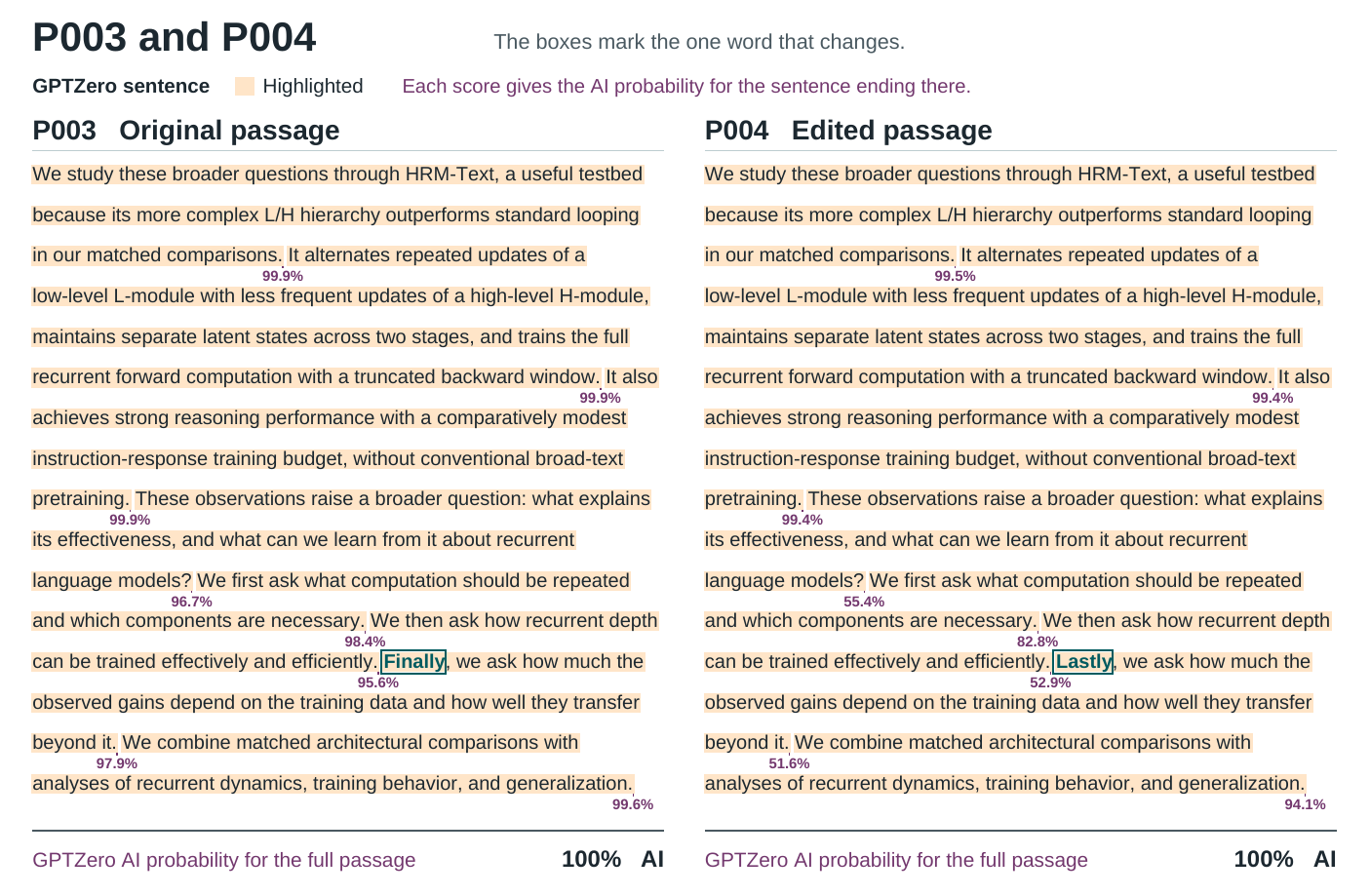}
\caption{ GPTZero on \passageid{P003} and \passageid{P004}. We changed \emph{Finally} to \emph{Lastly}. Even the sentence just before that word gets a different AI probability (95.6\% on the left, 52.9\% on the right). GPTZero highlights it in both versions.}\label{fig:P003-P004}\label{passage:P003}\label{passage:P004}
\end{figure}

\begin{figure}[!htbp]
\centering
\includegraphics[width=\linewidth,height=0.84\textheight,keepaspectratio,alt={P040 and P369 with their GPTZero sentence scores.}]{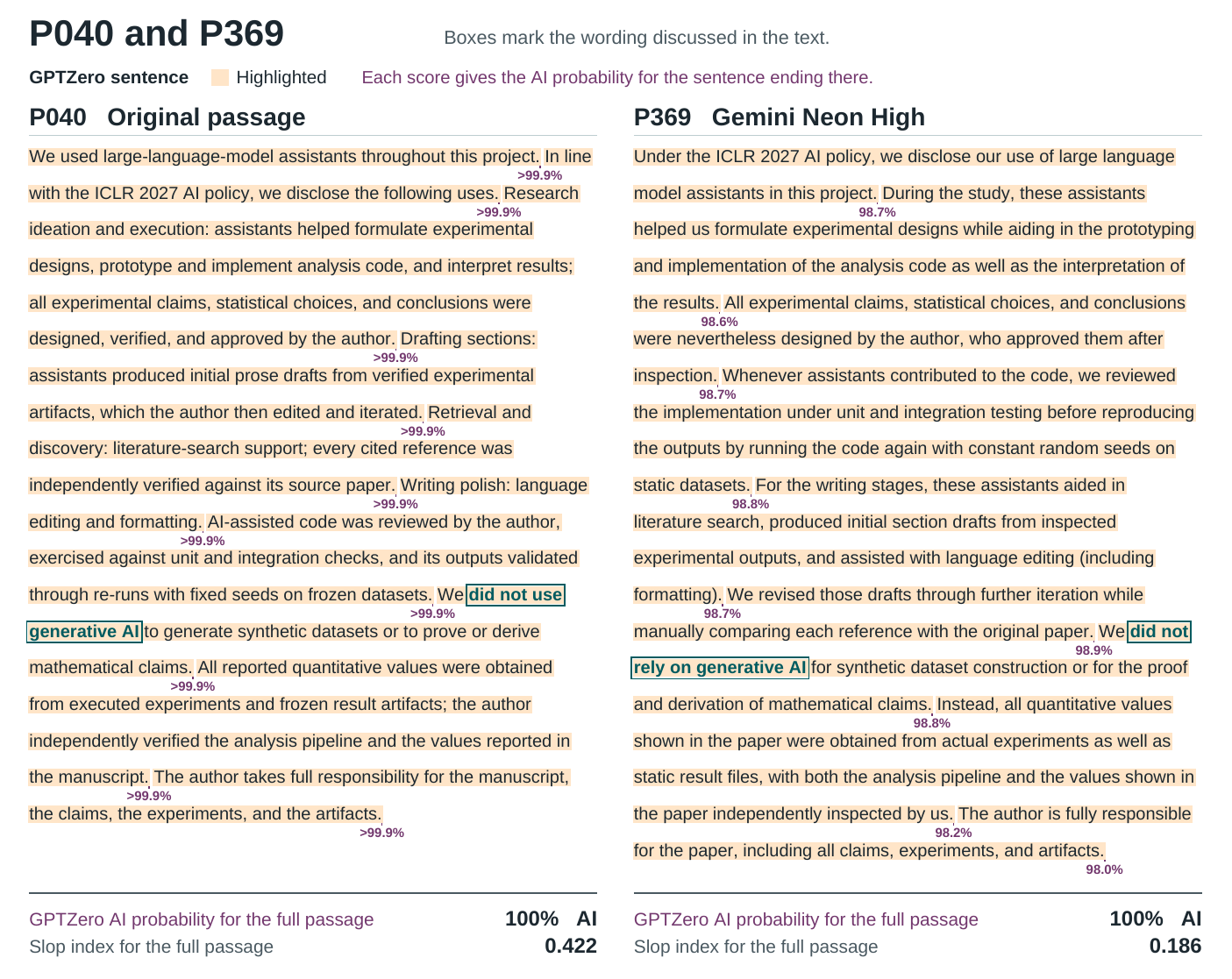}
\caption{\passageid{P040} says the authors “did not use generative AI”. In \passageid{P369} this becomes “did not rely on generative AI”. GPTZero assigns both passages a 100\% AI probability (Section~\ref{sec:layer_findings}).}\label{fig:P040-P369}\label{passage:P040}\label{passage:P369}
\end{figure}

{This section shows the complete passages behind the examples in Section~\ref{sec:detectors}. Figures~\ref{fig:P005-P006} and~\ref{fig:P003-P004} show passages before and after a single-word edit. Both show cross-sentence spillover. Figure~\ref{fig:P040-P369} shows a passage before and after all five passes of coarse-to-fine revision. GPTZero gives both versions a 100\% AI probability.\par}

\clearpage

\clearpage

\clearpage

\end{document}